\documentclass{article}
\usepackage[T1]{fontenc}
\usepackage{wrapfig}
\usepackage{iclr2027_conference,times}

\usepackage{amsmath,amsfonts,bm}

\def\eqref#1{equation~\ref{#1}}

\def\1{\bm{1}}

\DeclareMathAlphabet{\mathsfit}{\encodingdefault}{\sfdefault}{m}{sl}
\SetMathAlphabet{\mathsfit}{bold}{\encodingdefault}{\sfdefault}{bx}{n}

\usepackage{amsmath,amssymb,booktabs,graphicx,multirow,xcolor,hyperref,url,xspace}
\usepackage{colortbl,tabularx}
\definecolor{oursblue}{HTML}{E5F2F8}
\newcolumntype{R}[1]{>{\hsize=#1\hsize\linewidth=\hsize\raggedleft\arraybackslash}X}
\newcolumntype{C}[1]{>{\hsize=#1\hsize\linewidth=\hsize\centering\arraybackslash}X}
\usepackage{flafter,placeins}
\usepackage{algorithm,algpseudocode}
\makeatletter
\newdimen\paperwraptrim
\let\paper@startwrapping\WF@startwrapping
\def\WF@startwrapping{%
  \ifx\WF@wli\@empty
    \advance\WF@size-\paperwraptrim
  \fi
  \paper@startwrapping}
\makeatother
\newcommand{\compactfigurecaption}{%
  \setlength{\parskip}{0pt}%
  \setlength{\abovecaptionskip}{4pt}%
  \setlength{\belowcaptionskip}{0pt}}
\hypersetup{hidelinks}
\newcommand{\osr}{\textsc{OSR}\xspace}
\newcommand{\riq}{\textsc{RIQ}\xspace}
\iclrfinalcopy
\title{ResAR: Efficient Residual-Centric\\
Inference for Spacetime Autoregressive\\
Video Generation}
\author{%
  Minghe Li\textsuperscript{1}\thanks{\,This work was done during Minghe Li's internship at Rutgers University.\qquad\textsuperscript{\ensuremath{\dagger}}\,Corresponding author.}\quad
  Yang Sui\textsuperscript{2}\quad
  Xiao Jin\textsuperscript{3}\quad
  Yu Cheng\textsuperscript{4}\quad
  Bo Yuan\textsuperscript{5\ensuremath{\dagger}}\\[3pt]
  \normalfont\small
  \textsuperscript{1}Johns Hopkins University\quad
  \textsuperscript{2}Microsoft AI\quad
  \textsuperscript{3}Visko Platform, Inc.\\
  \normalfont\small
  \textsuperscript{4}Nanyang Technological University\quad
  \textsuperscript{5}Rutgers University}
\hypersetup{pdftitle={ResAR: Efficient Residual-Centric Inference for Spacetime Autoregressive Video Generation},
  pdfauthor={Minghe Li, Yang Sui, Xiao Jin, Yu Cheng, Bo Yuan}}
\begin{document}
\maketitle

\begin{abstract}
Spacetime autoregressive video models combine multiscale spatial generation
within each clip with temporal autoregression across clips, avoiding repeated
full-resolution denoising while enabling previously generated visual states to
be reused as context. This design, however, introduces two complementary inference
bottlenecks: attention computation becomes concentrated at late,
high-resolution scales, while reusable history creates a persistent
KV cache.
A natural solution is to sparsify attention and compress historical KV, but
the two are typically optimized with different proxy objectives. We observe
that once omitted attention is replaced by a cheap pooled correction, the
relevant quantity is no longer raw attention importance or standalone tensor
reconstruction error, but the \emph{output residual left unexplained by the
approximate attention operator}. Based on this observation, we introduce \textbf{ResAR},
a residual-centric inference framework that provides a shared post-correction
residual view for compute allocation and cache representation. We instantiate this principle with
Output-Sensitive Routing (\osr), which allocates token-level attention using
a proxy for post-correction residual risk, and Residual-Interaction
Quantization (\riq), which preserves pooled statistics and fits low-bit
history representations to residual K--V interactions. On InfinityStar, \osr achieves up to
$1.86\times$ end-to-end acceleration at native 720p/5s, while an orthogonal
FFN FP8 optimization increases the complete-system speedup to $2.01\times$.
At 480p/10s, \osr+\riq achieves up to $1.50\times$ speedup and
$5.74\times$ retained-history KV compression. Across both settings and tasks, these configurations largely preserve generation quality, with at most $0.31\%$ relative degradation in VBench and VBench-I2V scores.
\end{abstract}

\section{Introduction}
\label{sec:introduction}

\begin{figure}[!tb]
\compactfigurecaption
 \centering
 \includegraphics[width=1\textwidth]{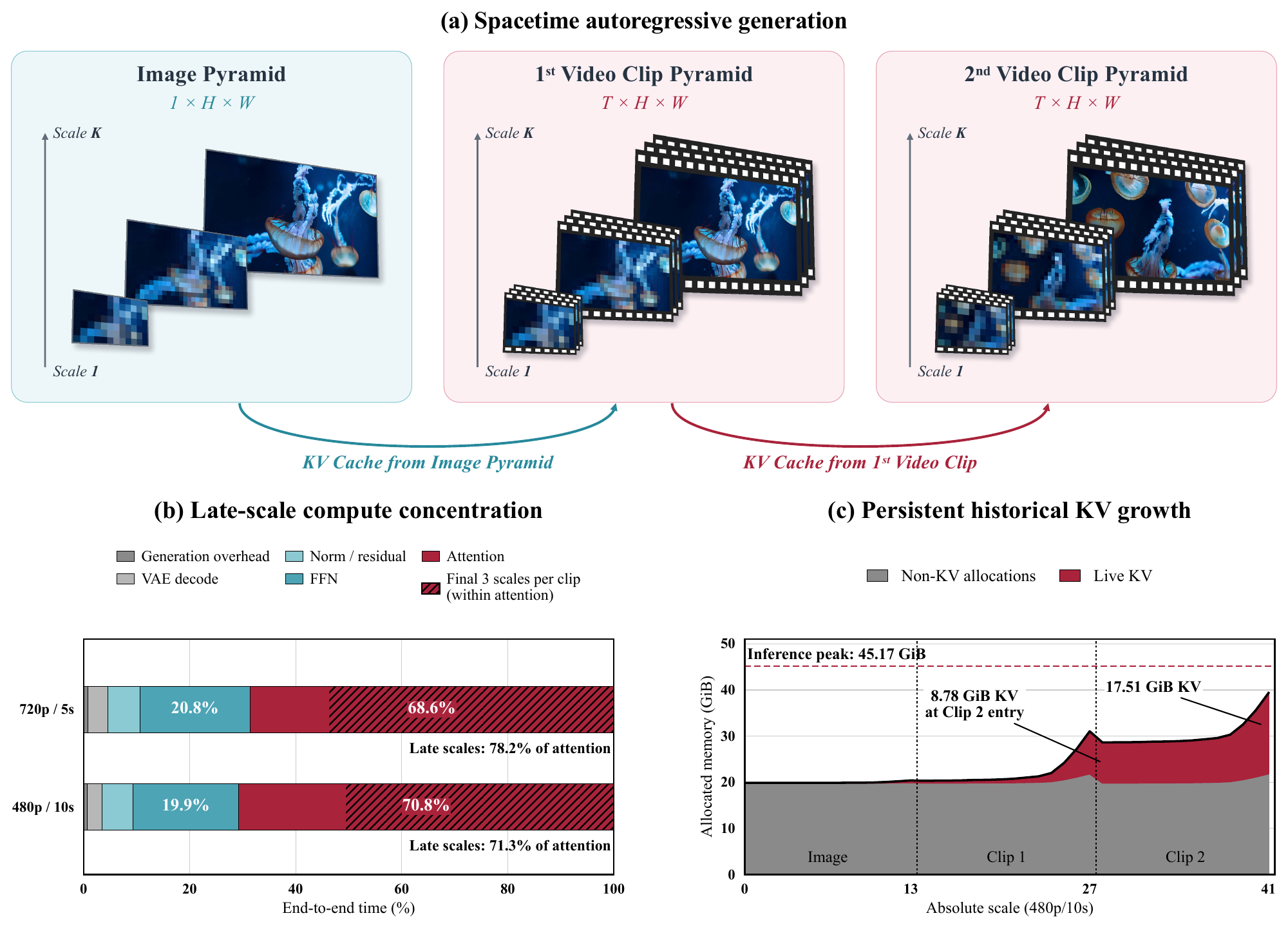}
 
\caption{\textbf{Spacetime autoregressive video generation and its inference bottlenecks.}
(a) Spacetime autoregression combines coarse-to-fine multiscale generation
within each clip with visual-context reuse across clips.
(b) Attention computation is concentrated at late high-resolution scales;
hatched regions denote the final three scales of each clip.
(c) Temporal context reuse introduces persistent historical KV, whose live
memory grows as current states accumulate during subsequent clip generation.
Together, spatial scale-up and temporal reuse create complementary compute and
memory bottlenecks.}
 \label{fig:spacetime-motivation}

\end{figure}

Spacetime autoregressive video generation extends visual autoregression along
two complementary axes: multiscale spatial refinement within each clip and
temporal autoregression across clips. Within a clip, visual representations
are generated from coarse to fine, with increasingly detailed grids predicted
in parallel conditioned on earlier scales
\citep{tian2024var,han2025infinity}. Across clips, previously generated visual
states can be reused as context for subsequent generation. InfinityStar is a
recent realization of this paradigm \citep{liu2025infinitystar}, combining
next-scale spatial generation with cross-clip temporal context reuse (Figure~\ref{fig:spacetime-motivation}(a)). By
avoiding repeated full-resolution denoising, this paradigm provides a
promising alternative to diffusion transformers for video generation
\citep{peebles2023dit,kong2024hunyuanvideo,wan2025wan}.

This spacetime structure incurs two inference bottlenecks. 
First, multiscale spatial refinement makes
computation highly nonuniform: as resolution grows, attention cost becomes
concentrated in a small number of late scales, where large current grids attend jointly to
text and previously generated visual context. On InfinityStar, attention
accounts for 68.6\% and 70.8\% of end-to-end latency for native 720p/5s and
480p/10s generation, respectively, and the final three scales of each video clip contribute
78.2\% and 71.3\% of total attention time
(Figure~\ref{fig:spacetime-motivation}(b)). Second, temporal autoregression introduces
persistent state: the historical KV cache must remain resident and is
repeatedly accessed throughout subsequent clip generation. At 480p/10s, live
KV grows to 17.51\,GiB as historical and current states coexist
(Figure~\ref{fig:spacetime-motivation}(c)). Efficient spacetime autoregressive inference
therefore requires addressing both \emph{late-scale attention computation} and
\emph{persistent historical state}.

A natural response to these bottlenecks is to sparsify expensive attention and
compress the history cache. Existing methods, however, generally optimize the
two using different proxy objectives. Sparse attention identifies important
interactions from attention scores, geometry, semantic structure, or learned
routing
\citep{zhang2025sta,xi2025sparsevideogen,yang2025sparsevideogen2,
zhang2025spargeattn,zhang2025vsa}, while KV quantization primarily seeks to
preserve cached tensors under reduced precision
\citep{liu2024kivi,hooper2024kvquant,xi2026quantvideogen}. Recent
correction- and error-aware sparse methods explicitly account for approximation
error \citep{li2026pisa,li2026solattn,zhou2026svgear,taghavi2026sparsepr},
but they remain focused on compute selection; cache representation is still
largely optimized as a separate problem.

Our key observation is that \emph{output correction changes the optimization
target}. Pooled correction represents an omitted block by its mean key
and value, so skipping token-level computation still retains an inexpensive
estimate of that block's contribution. After pooled correction, attention mass alone does not determine
a block's contribution to output error: a high-mass block may be accurately
approximated, whereas a lower-mass block may retain a substantial residual.
Compute allocation should therefore account for what the correction leaves
unexplained, rather than only how much attention a block receives.
The same principle applies to cache compression. Small elementwise KV
reconstruction error need not preserve the block statistics used by pooled
correction or the residual K--V interactions beyond those statistics.
Quantization should thus preserve the information needed by the corrected
attention operator.

To characterize the remaining error, we write
\begin{equation}
O_{\rm dense}=O_{\rm approx}+\Delta O_{\rm res},
\label{eq:intro-residual}
\end{equation}
where $O_{\rm approx}$ combines exact contributions from selected
interactions with pooled correction for omitted blocks under a shared
softmax normalization. The post-correction output residual
$\Delta O_{\rm res}$ measures the discrepancy that remains after both
contributions are included. It therefore provides a common reference
for assessing which interactions require token-level computation and
which information compressed history should retain.

\begin{wrapfigure}{R}{0.38\textwidth}
\global\paperwraptrim=1\baselineskip
\compactfigurecaption
\centering
\includegraphics[width=\linewidth]{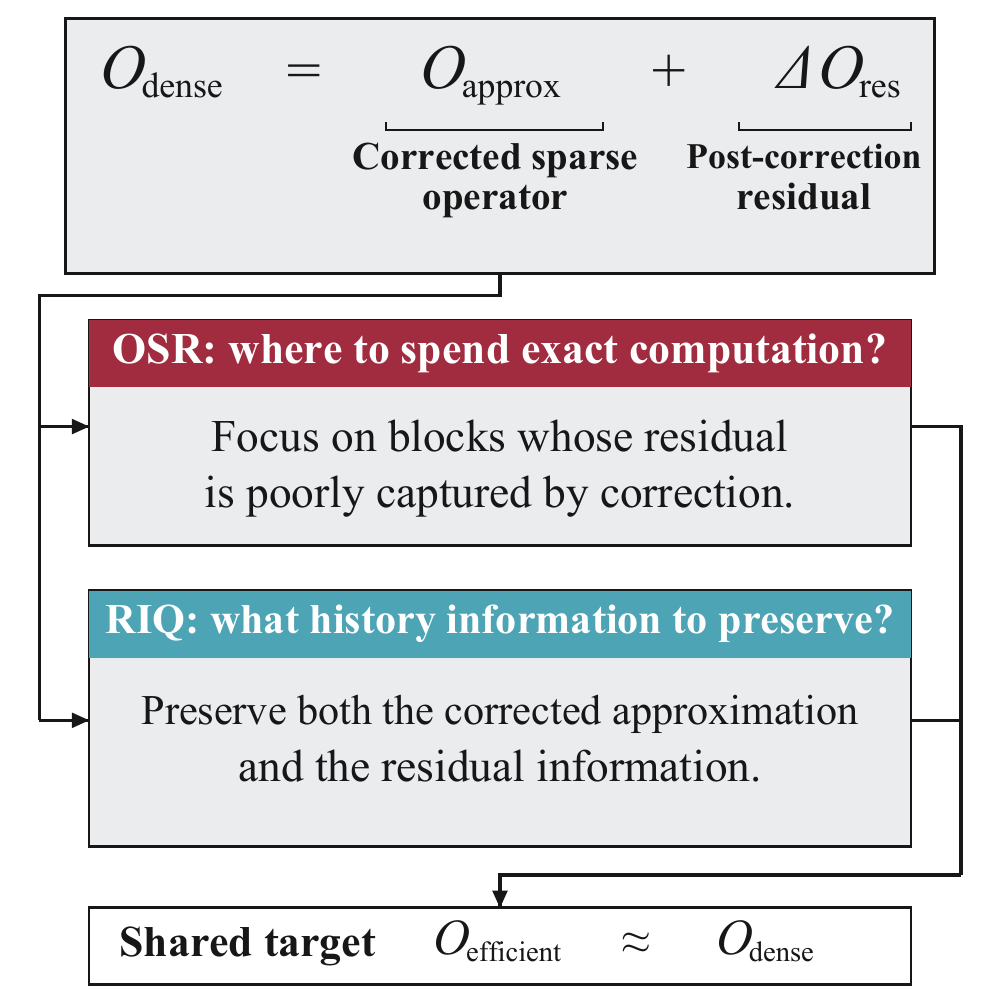}
\par\vspace{-6pt}
\caption{\textbf{Overview of ResAR.}
OSR allocates token-level computation to blocks with large predicted
post-correction residuals; RIQ preserves pooled statistics and residual
K--V interactions in compressed history.}
\label{fig:residual-overview}
\end{wrapfigure}

Building on this residual view, we propose \textbf{ResAR},
a residual-centric inference framework for spacetime autoregressive
video generation (Figure~\ref{fig:residual-overview}).
ResAR comprises two complementary mechanisms.
Output-Sensitive Routing (\osr) uses compact block and query statistics
to estimate residual risk for compute allocation, while
Residual-Interaction Quantization (\riq) encodes reusable history
to support both pooled correction and token-level attention.
We evaluate these components on a spacetime autoregressive video generation model,
targeting late-scale computation and persistent history, respectively.

\par

Our contributions are:
\par\noindent\textbullet\enspace We formulate corrected sparse attention through its
\textbf{post-correction output residual}, providing a shared residual-based
design perspective for compute allocation and persistent-cache
representation.
\par\noindent\textbullet\enspace Guided by this residual view, we develop two training-free mechanisms.
\textbf{OSR} estimates post-correction routing risk from compact block and
query statistics, while \textbf{RIQ} preserves pooled statistics and
residual K--V interactions under INT2 history-cache compression.
\par\WFclear
\par\noindent\textbullet\enspace We evaluate the ResAR inference stack for spacetime autoregressive video generation using InfinityStar as the experimental backbone. At native 720p/5s, \osr achieves $1.86\times$/$1.82\times$ end-to-end speedup for
text-to-video (T2V)/image-to-video (I2V), increasing to
$2.01\times$/$1.99\times$ with orthogonal FFN FP8 optimization.
At 480p/10s, \osr+\riq achieves $1.50\times$/$1.47\times$ end-to-end speedup for
T2V/I2V and $5.74\times$ retained-history KV compression. Aggregate VBench
and VBench-I2V scores remain close to dense references across both regimes.

\section{Related Work}
\label{sec:related}

\paragraph{Efficient visual autoregressive generation.}
For image generation, VAR and Infinity predict finer spatial grids in parallel conditioned on coarser scales \citep{tian2024var,han2025infinity}, in contrast to iterative diffusion denoising \citep{peebles2023dit,kong2024hunyuanvideo,wan2025wan} and token-wise autoregression \citep{sun2024llamagen}. Acceleration methods for multiscale autoregression exploit token and scale redundancy \citep{guo2025fastvar,mao2026lazyvar}, reduce attention cost through sparsity and lower-precision computation \citep{xie2024litevar}, and adapt cache allocation across scales \citep{li2025scalekv}. For video generation, InfinityStar extends this multiscale paradigm through cross-clip visual-context reuse \citep{liu2025infinitystar}, while FastSTAR accelerates this setting through token pruning and partial refinement updates \citep{yune2026faststar}.
SparSTAR selects contiguous key blocks from current query/key activations
at each target scale and head, preserving all tokens and refinement scales
\citep{lee2026sparstar}. Our method also preserves the native generation
schedule, but scores the residual left by pooled correction and additionally
compresses reusable history. This connects the choice of token-level
computation to the information retained in the cache.

\paragraph{Sparse attention with output correction.}
Video sparse attention reduces computation through geometric masks
\citep{zhang2025sta,li2025radial}, content-adaptive routing
\citep{xi2025sparsevideogen,zhang2025spargeattn,yang2025sparsevideogen2},
or learned tile selection \citep{zhang2025vsa}. Beyond selection alone, PISA
and Sol-Attn approximate omitted contributions through Taylor- or
proxy-based correction \citep{li2026pisa,li2026solattn}, while SVG-EAR and
SparsePR incorporate output-error information through denser probes or
residual fitting \citep{zhou2026svgear,taghavi2026sparsepr}. These works
establish the importance of approximation-aware sparse attention. OSR instead derives its routing proxy from the post-correction residual of the executed approximate operator: compact block moments and query
statistics estimate residual risk after pooled correction, without semantic
regrouping or dense-output probes.

\paragraph{KV cache quantization.}
Language-model KV quantizers address asymmetric K/V statistics and outliers
\citep{liu2024kivi,hooper2024kvquant}, redistribute activation ranges through
rotations \citep{ashkboos2024quarot,su2025rotatekv}, or combine mean-centering
with layer-adaptive precision \citep{joshi2025tada}. For video generation,
QVG exploits spatiotemporal redundancy through semantic-aware smoothing and
progressive residual quantization \citep{xi2026quantvideogen}, while related
work corrects quantization-induced softmax bias between compressed history and
unquantized current tokens \citep{tuncer2026quantizedkeys}. RIQ accounts for pooled correction by retaining block statistics and fitting key scales to preserve the centered K--V interaction that
governs the leading content residual.

\section{Method}
\label{sec:method}

We first specify which tokens are visible to attention, then derive
the error introduced by replacing some token-level interactions with block
averages. This decomposition motivates two decisions: OSR chooses which
blocks to compute at token resolution, and RIQ chooses how to store
reusable history in low precision.

\subsection{Attention in Spacetime Autoregressive Generation}
\label{sec:preliminaries}

\begin{wrapfigure}{R}{0.40\textwidth}
\global\paperwraptrim=0pt
\compactfigurecaption
\centering
\includegraphics[width=\linewidth,clip]{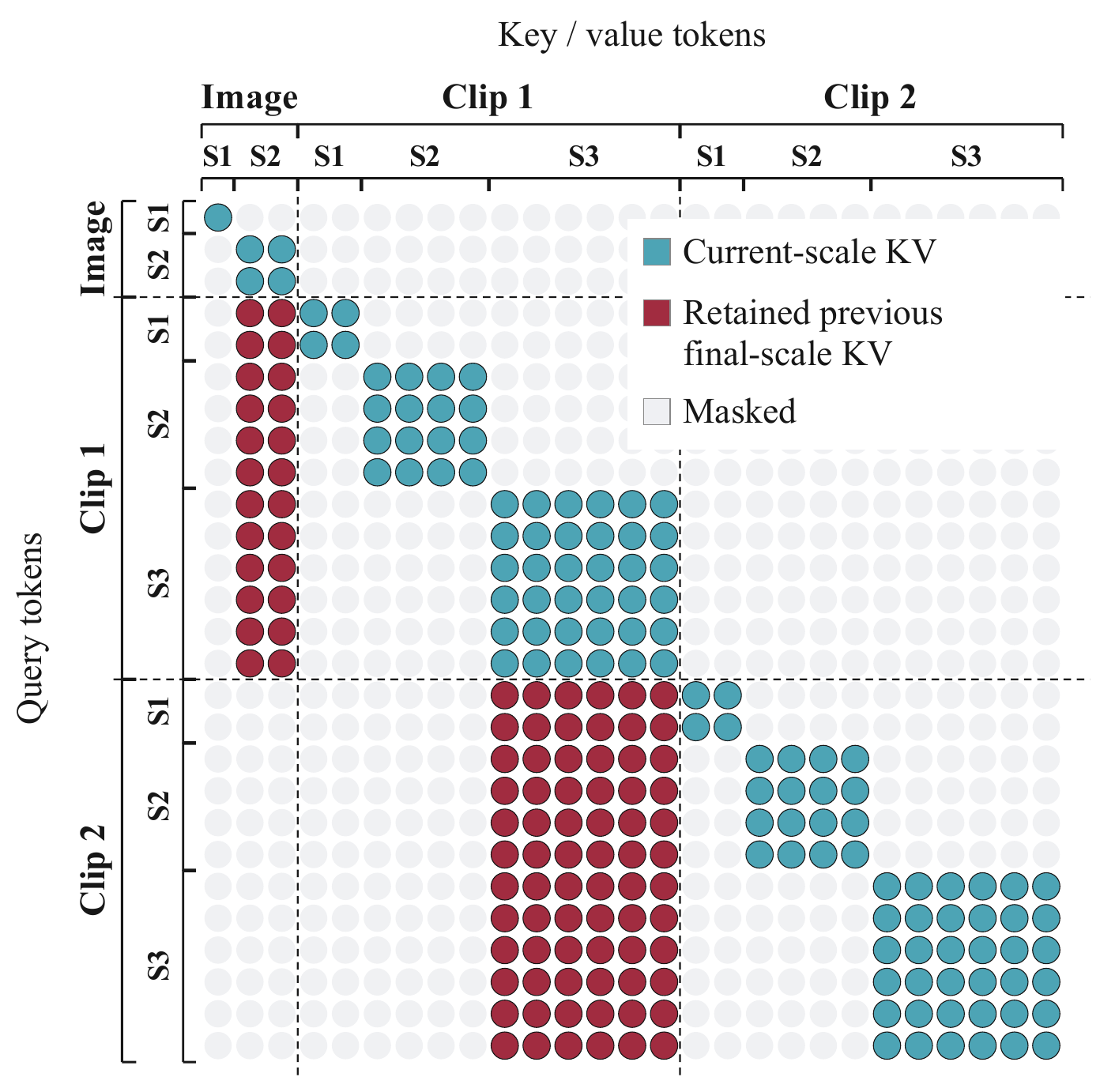}
\par\vspace{-6pt}
\caption{\textbf{Native visibility in SSA.}}
\label{fig:ssa-visibility}
\end{wrapfigure}

In the spacetime autoregressive models considered here, attention
follows a spacetime sparse attention (SSA) pattern
\citep{liu2025infinitystar}. At each spatial scale, queries attend to
text ($\mathcal I_T$), reusable history ($\mathcal I_H$), and
current-scale visual tokens ($\mathcal I_C$).
As illustrated in Figure~\ref{fig:ssa-visibility}, history retains
the preceding clip's final-scale visual KV, while other historical
scales are masked. The first clip conditions on image history;
subsequent clips reuse video history. S1--S3 denote increasing
spatial scales.

All visible sources share a single softmax normalization.
With head dimension $d$ and scaled query $q=Q/\sqrt d$,
the attention output is
\begin{equation}
O_{\rm dense}(q)=
\frac{
\sum_{u\in\{T,H,C\}}\sum_{i\in\mathcal I_u}
e^{q^\top K_i}V_i
}{
\sum_{u\in\{T,H,C\}}\sum_{i\in\mathcal I_u}
e^{q^\top K_i}
}.
\label{eq:dense-attention}
\end{equation}
\par\WFclear
Throughout, $O_{\rm dense}$ denotes exact attention over all tokens
visible under the SSA mask. SSA determines which context is available;
OSR further reduces computation within that visible context.

\subsection{Residual Decomposition of Corrected Sparse Attention}
\label{sec:residual-view}

We first isolate sparsification error assuming unquantized KV: selected
blocks use their original tokens, and omitted blocks receive pooled
correction. Section~\ref{sec:riq} addresses the additional error from
quantizing history. Partition visual KV into blocks of up to $B$ valid
tokens. For a block $b$ of size $n_b\leq B$, let
$Z_b=\sum_{i\in b}e^{q^\top K_i}$ be its softmax mass and
$N_b=\sum_{i\in b}e^{q^\top K_i}V_i$ its value-weighted sum.
With block means $\bar K_b$ and $\bar V_b$, zeroth-order pooled
correction~\citep{li2026solattn} uses
\begin{equation}
\widehat Z_b=n_b e^{q^\top\bar K_b},
\qquad
\widehat N_b=\widehat Z_b\bar V_b .
\label{eq:zero-correction}
\end{equation}
This replaces a block's individual query--key comparisons by one
comparison with its mean key. The factor $n_b$ preserves its token count,
and the mean value supplies its pooled content. Blocks assigned token-level
computation retain their individual keys and values.

\begin{samepage}
Let $\mathcal U$ denote the omitted visual blocks.
Let $N_{\rm exact}$ and $Z_{\rm exact}$ denote the numerator and
normalization contributions from selected visual blocks and
non-sparsified tokens.
The corrected sparse operator is
\begin{equation}
O_{\rm approx}
=\frac{N_{\rm approx}}{Z_{\rm approx}}
=\frac{N_{\rm exact}+\sum_{b\in\mathcal U}\widehat N_b}
       {Z_{\rm exact}+\sum_{b\in\mathcal U}\widehat Z_b}.
\label{eq:approx-operator}
\end{equation}
Token-level and pooled contributions thus share a single softmax normalizer.
\par\end{samepage}

Define the omitted blocks' numerator and mass errors as
$\delta N=\sum_{b\in\mathcal U}(N_b-\widehat N_b)$ and
$\delta Z=\sum_{b\in\mathcal U}(Z_b-\widehat Z_b)$, respectively.
Because $N_{\rm dense}=N_{\rm approx}+\delta N$ and
$Z_{\rm dense}=Z_{\rm approx}+\delta Z$, subtracting the two normalized
outputs gives the exact identity
\begin{equation}
O_{\rm dense}
=
O_{\rm approx}
+
\underbrace{
\frac{\delta N-O_{\rm approx}\delta Z}
     {Z_{\rm approx}+\delta Z}
}_{\Delta O_{\rm res}} .
\label{eq:residual-decomposition}
\end{equation}
With unquantized selected KV, $\Delta O_{\rm res}$ is precisely the error
left by pooling. To characterize it, center each omitted block:
$dK_i=K_i-\bar K_b$, $dV_i=V_i-\bar V_b$, and $x_i=q^\top dK_i$.
Let $\mathbb E_b$ denote the mean over its $n_b$ valid tokens. Then
$\mathbb E_b[dK_i]=\mathbb E_b[dV_i]=0$. Define
$h_b=\mathbb E_b[(e^{x_i}-1)dV_i]$ and
$m_b=\mathbb E_b[e^{x_i}]-1$. The former measures value residuals
correlated with key logits; the latter measures excess softmax mass.
The block errors satisfy
$\delta N_b=\widehat Z_b(h_b+m_b\bar V_b)$ and
$\delta Z_b=\widehat Z_bm_b$. Substituting these into
Equation~\ref{eq:residual-decomposition} exposes each omitted block's
contribution to output error:
\begin{equation}
\Delta O_{\rm res}
=
\frac{
\sum_{b\in\mathcal U}
\widehat Z_b
\left[
h_b+m_b(\bar V_b-O_{\rm approx})
\right]
}{
Z_{\rm approx}
+
\sum_{b\in\mathcal U}\widehat Z_bm_b
}.
\label{eq:corrected-residual}
\end{equation}

The two terms describe different ways pooling can change the output.
The content term $h_b$ captures value detail correlated with attention
scores inside a block. The excess-mass term $m_b$ changes how strongly
that block is weighted relative to the rest of the context; its effect
also depends on $\bar V_b-O_{\rm approx}$. For example, if a block's
query--key logits are all equal, both terms vanish and pooling is exact
for that block, even if it receives substantial attention mass.

Let $R_K,R_V\in\mathbb R^{n_b\times d}$ stack the centered residuals.
When within-block centered logits $x_i$ are small, expanding $e^{x_i}$
gives the leading terms:
\begin{equation}
h_b
\approx
\frac{1}{n_b}R_V^\top R_K q,
\qquad
m_b
\approx
\frac{1}{2n_b}q^\top R_K^\top R_K q.
\label{eq:shared-residual-expansion}
\end{equation}
The first-order term in $m_b$ vanishes because the keys are centered.
Thus, the leading content term depends on the K--V cross-moment
$R_K^\top R_V$, and the leading mass term depends on key covariance
$R_K^\top R_K$. This Taylor approximation requires small centered logits;
Equation~\ref{eq:corrected-residual} itself is exact.

\begin{figure}[!t]
\compactfigurecaption
 \centering
 \includegraphics[width=\textwidth]{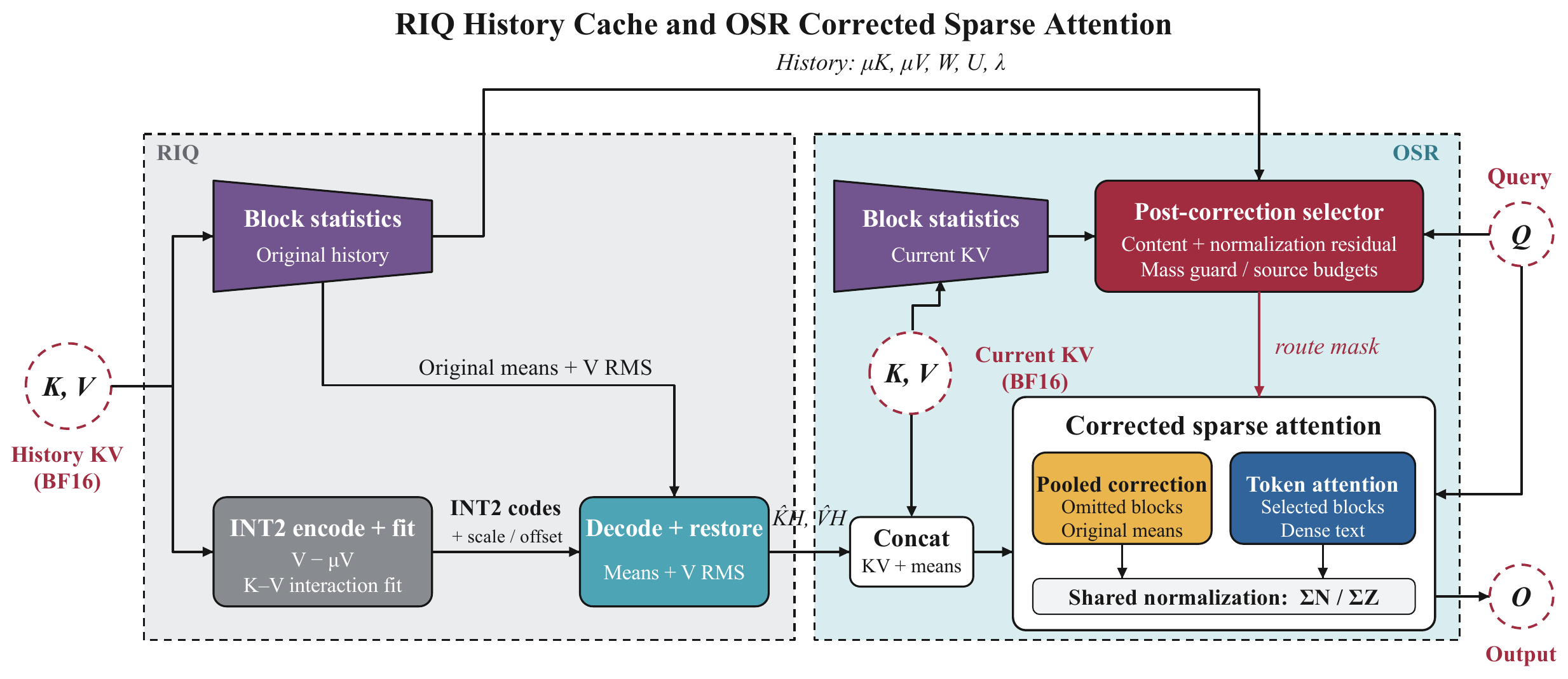}
 \par\vspace{-6pt}
 \caption{\textbf{Operator-level implementation of ResAR.}
OSR uses query and block statistics to route visual blocks between token-level
attention and pooled correction, while RIQ stores pooled statistics together
with compressed history residuals. Selected and corrected contributions share
a single softmax normalization, implementing the compute- and memory-side
objectives derived in Section~\ref{sec:residual-view}.}
\label{fig:operator-organization}
\end{figure}

These motivate two components (Figure~\ref{fig:operator-organization}).
Output-sensitive routing (OSR) estimates the query-dependent error of pooling
each block. Residual-interaction quantization (RIQ) stores the means required
for correction and compresses historical residuals with an interaction-aware
objective.

\subsection{Output-Sensitive Routing}
\label{sec:osr}

OSR routes visual blocks by the estimated effect of replacing their tokens
with pooled correction. It evaluates high-risk blocks at token resolution
and pools the rest.

\paragraph{Low-rank residual statistics.}
The moments in Equation~\ref{eq:shared-residual-expansion} are
$d\times d$ matrices. OSR instead summarizes each block along one direction
of key variation. Starting from $w_0=\operatorname{unit}(dK_1)$, one power
iteration and two projections give
\begin{equation}
W_b=\operatorname{unit}\!\left(\mathbb E_b[dK_i(dK_i^\top w_0)]\right),
\quad U_b=\mathbb E_b[dV_i t_i],
\quad \lambda_b=\mathbb E_b[t_i^2],
\label{eq:osr-moments}
\end{equation}
where $t_i=dK_i^\top W_b$ and
$\operatorname{unit}(x)=x/\sqrt{\|x\|_2^2+\epsilon}$.
$W_b$ estimates a leading key direction, $\lambda_b$ its projected
variance, and $U_b$ the associated K--V cross-moment. Along this direction,
$W_bU_b^\top$ approximates $R_K^\top R_V/n_b$ and
$\lambda_bW_bW_b^\top$ approximates $R_K^\top R_K/n_b$.

For a query block with mean $\bar q$ and diagonal variance $\sigma_q^2$,
we estimate the second moment of $q^\top W_b$ as
$r_b^2=(\bar q^\top W_b)^2+\langle\sigma_q^2,W_b^2\rangle$.
This uses a diagonal approximation to the query covariance.

\paragraph{Correction-aware omission risk.}
Equation~\ref{eq:corrected-residual} also weights each block by its
softmax mass. For a context domain $\mathcal D$, we approximate it using
block statistics. Set
$\ell_b=\log n_b+\bar q^\top\bar K_b$ and
$v_b=\sqrt{\langle\sigma_q^2,\bar K_b^2\rangle}$, and compute
\begin{equation}
O_0^{\mathcal D}
=
\frac{\sum_{j\in\mathcal D}e^{\ell_j}\bar V_j}
     {\sum_{j\in\mathcal D}e^{\ell_j}},
\qquad
\bar p_b^{\mathcal D}
=
\min\!\left\{
1,\,
\frac{e^{\ell_b+\kappa v_b}}
     {\sum_{j\in\mathcal D}e^{\ell_j-\kappa v_j}}
\right\},
\label{eq:osr-domain}
\end{equation}
with $\kappa=0.5$.
$O_0^{\mathcal D}$ anchors the output scale. To compute $\bar p_b^{\mathcal D}$, we shift the numerator logit
upward by $\kappa v_b$ and each denominator logit downward by
$\kappa v_j$. These heuristic weights need not sum to one. The global
domain covers visible context, while source domains contain eligible
history or current-context blocks.

Approximate the content and excess-mass terms, respectively, by
\begin{equation*}
A_b^{\mathcal D}
=
\bar p_b^{\mathcal D}
\frac{r_b\|U_b\|_2}
     {\|O_0^{\mathcal D}\|_2+\epsilon},
\qquad
B_b^{\mathcal D}
=
\frac{1}{2}\bar p_b^{\mathcal D}r_b^2\lambda_b .
\end{equation*}

We combine them into a routing cost:
\begin{equation}
\widetilde\rho_b^{\mathcal D}(\tau)
=
\frac{A_b^{\mathcal D}}{\tau}
+
B_b^{\mathcal D}
+
\gamma\bar p_b^{\mathcal D}.
\label{eq:osr-risk}
\end{equation}
$A_b^{\mathcal D}$ estimates content error; $B_b^{\mathcal D}$ tracks
excess mass but omits its output-dependent factor
$(\bar V_b-O_{\rm approx})$. The last term guards high-mass blocks.
The first two terms therefore estimate what pooling misses, while
the guard conservatively retains influential blocks that these compact
estimates may undervalue. The scores are computed before token-level
attention, using block and query summaries rather than dense-output probes.
The parameter $\tau>0$ rescales the content term and can therefore
change the block ranking. This cost is a routing heuristic, not a
certified output-error bound.

\paragraph{Source-aware budgeting.}
Global normalization can underweight blocks that are important
within a smaller source. We score each visual block both globally and within its source
$s(b)\in\{H,C\}$. We take the larger score and pool low-score blocks
under a unit budget:
\begin{equation*}
\widetilde c_b=
\max\{\widetilde\rho_b^{\mathrm{global}}(\tau),
      \widetilde\rho_b^{s(b)}(\tau)\},
\qquad
\sum_{b\in\mathcal U}\widetilde c_b\le1.
\vspace{-2mm}
\end{equation*}
Mandatory-retention rules apply after selection. A histogram approximates
this selection without a full sort, so density adapts per head and query
block. The unit budget is measured in proxy-score units and has no formal
error guarantee.

\paragraph{Corrected sparse output.}
Selected blocks enter token-level attention; omitted blocks contribute
Equation~\ref{eq:zero-correction}. Text and protected tokens share the
normalizer in Equation~\ref{eq:approx-operator}. With RIQ, selected
historical tokens use reconstructed KV, so the implemented output also
includes quantization error. Block moments affect routing only; correction
remains zeroth order. CFG branches share routes and query statistics, while
native visibility and GQA are preserved (Algorithm~\ref{alg:osr} in
Appendix~\ref{sec:moment-construction}).

\subsection{Residual-Interaction Quantization}
\label{sec:riq}

RIQ compresses reusable history. The blockwise quantities $h_b$ and $m_b$ also characterize selected blocks' token-level contributions beyond pooling. Guided by their leading terms in Equation~\ref{eq:shared-residual-expansion}, we retain original means for pooled correction, quantize value residuals, and fit key scales to reduce K--V interaction distortion while regularizing key reconstruction error.
The same cached block can be pooled for one query and selected for
another. Its representation must therefore support both uses: original
statistics supply the pooled contribution, while decoded residuals supply
the token-level detail beyond that contribution.

\paragraph{Operator-aligned mean--residual representation.}
For each history block, write $K=\mathbf1\mu_K^\top+R_K$ and
$V=\mathbf1\mu_V^\top+R_V$, where $\mu_K,\mu_V$ are original block means
and $R_K,R_V$ are centered residuals. RIQ stores the means and OSR summaries explicitly and encodes
residuals in INT2 (Figure~\ref{fig:operator-organization}). Pooled history
blocks use the original means; selected ones decode token residuals. Current
KV, text, and incomplete or protected history tails remain BF16. Only
complete $B$-token history blocks are quantized.

\paragraph{Value residual quantization and restoration.}
For values, we fit 2-bit affine codes per token and 64-channel group
with three assignment/fitting iterations. Let $\widetilde R_V$ be the
decoded residual. Remove its blockwise channel mean and restore its
original root-mean-square (RMS) magnitude:
\begin{equation}
\widehat V_i
=
\mu_V+
\frac{r_V}{\sqrt{\widetilde r_V^2+\epsilon}}
\left(
\widetilde R_{V,i}
-
\operatorname{mean}_j\widetilde R_{V,j}
\right).
\label{eq:riq-v-restore}
\end{equation}
Here $r_V$ and $\widetilde r_V$ are the RMS values of $R_V$ and the
centered decoded residual, respectively; $\widehat R_V$ denotes the
restored centered residual. Means use BF16; RMS and affine parameters use
FP16.

\paragraph{Interaction-aware key fitting.}
The leading content term would be preserved if reconstructed residuals
satisfied
$\widehat R_K^\top\widehat R_V\approx R_K^\top R_V$.
We fit keys against original $R_V$ to isolate key-induced distortion.
This surrogate does not capture all error from quantized values; value
restoration above addresses their mean and magnitude separately.

First quantize each key channel over $B$ tokens with 2-bit affine codes.
Fix integer codes $C\in\{0,1,2,3\}^{B\times d}$ and center each column
as $T=C-\mathbf1\operatorname{mean}_i(C_i)^\top$. With
$\widehat R_K(s)=T\operatorname{diag}(s)$ and
$E_K(s)=\widehat R_K(s)-R_K$, we fit
\begin{equation}
\min_s\;
\frac{\|E_K(s)^\top R_V\|_F^2}
     {\max(\|R_V\|_F^2/B,\epsilon)}
+\lambda\|E_K(s)\|_F^2 .
\label{eq:riq-interaction}
\end{equation}

The interaction and reconstruction terms play complementary roles.
Holding the original $R_V$ fixed and writing $\hat R_K=R_K+E_K$,
key quantization perturbs the cross-moment by $E_K^\top R_V$
and the key covariance by
$R_K^\top E_K+E_K^\top R_K+E_K^\top E_K$ (Equation~7).
Their Frobenius norms are bounded by
$\|E_K\|_F\|R_V\|_F$ and
$2\|R_K\|_F\|E_K\|_F+\|E_K\|_F^2$, respectively.
Thus, K-MSE provides a principled reconstruction baseline that indirectly constrains both moments.
However, K-MSE weights key errors uniformly, whereas
$\|E_K^\top R_V\|_F^2
=\sum_c e_c^\top R_VR_V^\top e_c$
weights them according to their interaction with value residuals.
Interaction fitting therefore directly targets cross-moment distortion,
while the $\lambda\|E_K\|_F^2$ term retains reconstruction regularization
and indirect control of the key covariance.
Neither term directly optimizes the excess-mass residual.

With codes fixed, this quadratic objective separates by key channel.
Define $M=R_VR_V^\top/\max(\|R_V\|_F^2/B,\epsilon)+\lambda I$.
For channel $c$, the fitted quantization scale is
\begin{equation}
s_c=
\operatorname{clip}\!\left(
\frac{t_c^\top M r_{K,c}}
     {\max(t_c^\top M t_c,\epsilon)},
\,0.5s_{{\rm old},c},\,1.5s_{{\rm old},c}
\right).
\label{eq:riq-scale-fit}
\end{equation}
Here $t_c$ and $r_{K,c}$ are column $c$ of $T$ and $R_K$;
$s_{{\rm old},c}$ is the initial reconstruction scale. Clipping limits
deviation from that scale. We use $B=64$ and set $\lambda=1$ based on the scan in Appendix~\ref{sec:riq-sensitivity}. Fitting occurs once when
history enters the cache, without future queries or dense outputs. Only
packed INT2 codes and compact metadata persist. The same codes support
reconstruction-oriented scales for dense reads and interaction-fitted scales
for corrected sparse reads. Appendix~\ref{sec:quant-fit-details} provides
the encoding and read procedures (Algorithm~\ref{alg:riq}) and the affine-fitting
subroutine (Algorithm~\ref{alg:riq-affine}).

\section{Experiments}
\label{sec:experiments}

\subsection{Experimental Setup}
\label{sec:protocol}

\paragraph{Workloads and baselines.}
We evaluate InfinityStar~\citep{liu2025infinitystar} on T2V and I2V
at native 720p/5s and 480p/10s, covering high-resolution generation
and longer-duration generation with cross-clip KV reuse.
All experiments use a single NVIDIA H200 and official image--text
pairs for I2V.
At 720p/5s, we compare Dense, PISA~\citep{li2026pisa},
Sol-Attn~\citep{li2026solattn}, SVG2~\citep{yang2025sparsevideogen2},
FastSTAR~\citep{yune2026faststar}, SVG-EAR~\citep{zhou2026svgear},
SparSTAR~\citep{lee2026sparstar}, and OSR with or without FFN FP8.
At 480p/10s, we compare Dense and OSR combined with
KIVI INT2~\citep{liu2024kivi}, QVG INT2~\citep{xi2026quantvideogen},
or RIQ.
Dense is the native InfinityStar baseline; all accelerated methods
share common system optimizations.
Implementation details and a dense-attention control isolating these
optimizations appear in Appendices~\ref{sec:implementation-details}
and~\ref{sec:system-component-ablation}, respectively.
We use $\tau=1.6$, $\gamma=0.3$, $\kappa=0.5$, and 64-token blocks,
with parameter sensitivity reported in
Appendix~\ref{sec:osr-parameter-sensitivity}.
OSR sparsifies scales 27--29 at 720p/5s and scales 27 and 39--41
at 480p/10s, corresponding to Clip~1's final scale and
Clip~2's final three scales.

\paragraph{Metrics.}
We measure framewise fidelity to Dense using PSNR,
SSIM~\citep{wang2004ssim}, and AlexNet-based LPIPS~\citep{zhang2018lpips},
and generation quality using VBench~\citep{huang2023vbench} for T2V
and VBench-I2V~\citep{huang2025vbenchpp} for I2V on their official
evaluation sets with five seeds.
Efficiency is measured by end-to-end latency and global attention density.
Appendices~\ref{sec:benchmark-uncertainty}
and~\ref{sec:measurement-protocol} detail benchmark score decomposition
and uncertainty, and efficiency measurement, respectively.

\begin{table}[!htb]
  \caption{\textbf{Quantitative comparison of T2V and I2V quality and efficiency at 720p/5s.}
  $^\dagger$FastSTAR is our reimplementation; Appendix~\ref{sec:speed-quality-tradeoff}
 compares end-to-end deployment configurations across operating points.}
 \label{tab:short-main}
 \centering\small
 \setlength{\tabcolsep}{3pt}
 \renewcommand{\arraystretch}{1.08}
 \begin{tabularx}{\textwidth}{@{}lC{.8}C{.95}C{1.4}C{.9}C{1}C{1}C{.95}@{}}
 \toprule
 Method & \shortstack{Time\\(s)$\downarrow$} & Speedup & \shortstack{Global\\density (\%)} & \shortstack{PSNR\\(dB)$\uparrow$} & SSIM$\uparrow$ & LPIPS$\downarrow$ & VB$\uparrow$ \\
 \midrule
 \multicolumn{8}{l}{\textit{T2V}} \\
 Dense & 56.49 & $1.00\times$ & 100.00 & $\infty$ & 1.0000 & 0.0000 & 84.76 \\
 PISA & 33.64 & $1.68\times$ & 23.30 & 30.36 & 0.8817 & 0.0696 & 84.09 \\
 Sol-Attn & 33.34 & $1.69\times$ & 23.95 & 29.80 & 0.8714 & 0.0771 & 83.99 \\
 SVG2 & 81.80 & $0.69\times$ & 27.73 & 30.88 & 0.8841 & 0.0678 & 84.03 \\
 SVG-EAR & 93.40 & $0.60\times$ & 27.72 & 31.33 & 0.8901 & 0.0642 & 84.63 \\
 SparSTAR & 36.31 & $1.56\times$ & 25.06 & 29.92 & 0.8747 & 0.0735 & 83.96 \\
 FastSTAR$^\dagger$ & 33.66 & $1.68\times$ & 41.32 & 28.03 & 0.8368 & 0.1146 & 83.69 \\
 \rowcolor{oursblue}
 OSR & 30.35 & $1.86\times$ & 19.45 & \textbf{32.31} & \textbf{0.9056} & \textbf{0.0537} & \textbf{84.82} \\
 \rowcolor{oursblue}
 OSR + FP8 & \textbf{28.08} & $\mathbf{2.01}\times$ & 19.46 & 32.04 & 0.9016 & 0.0557 & 84.53 \\
 \midrule
 \multicolumn{8}{l}{\textit{I2V}} \\
 Dense & 56.59 & $1.00\times$ & 100.00 & $\infty$ & 1.0000 & 0.0000 & 88.45 \\
 PISA & 33.41 & $1.69\times$ & 20.02 & 24.92 & 0.7926 & 0.1394 & 87.09 \\
 Sol-Attn & 33.62 & $1.68\times$ & 23.57 & 27.80 & 0.8584 & 0.0849 & 88.05 \\
 SVG2 & 74.94 & $0.76\times$ & 27.53 & 28.40 & 0.8660 & 0.0797 & 88.04 \\
 SVG-EAR & 105.15 & $0.54\times$ & 27.29 & 28.78 & 0.8727 & 0.0754 & 88.08 \\
 SparSTAR & 35.48 & $1.59\times$ & 24.79 & 27.42 & 0.8546 & 0.0866 & 88.15 \\
 FastSTAR$^\dagger$ & 34.87 & $1.62\times$ & 41.20 & 25.45 & 0.8086 & 0.1313 & 87.48 \\
 \rowcolor{oursblue}
 OSR & 31.11 & $1.82\times$ & 19.08 & \textbf{30.30} & \textbf{0.8972} & \textbf{0.0581} & \textbf{88.41} \\
 \rowcolor{oursblue}
 OSR + FP8 & \textbf{28.50} & $\mathbf{1.99}\times$ & 19.08 & 29.99 & 0.8926 & 0.0606 & 88.18 \\
 \bottomrule
 \end{tabularx}
\end{table}

\subsection{Main Results}
\label{sec:main-results}
\label{sec:short-results}
\label{sec:long-results}

We evaluate attention acceleration at 720p/5s and joint attention
acceleration and history compression at 480p/10s.

\paragraph{High-resolution generation (720p/5s).}
OSR alone achieves $1.86\times$/$1.82\times$ end-to-end speedup for
T2V/I2V (Table~\ref{tab:short-main}). Orthogonal FFN FP8 optimization
increases this to $2.01\times$/$1.99\times$, with 32.04/29.99\,dB PSNR. Restricting OSR to current visual KV, matching the sparse-source scope
of the diffusion-derived baselines, still yields $1.85\times$ T2V
speedup (Appendix~\ref{sec:current-only-control}).
Thus, its acceleration in this setting does not primarily depend on
sparsifying history. SVG2 and SVG-EAR rely on semantic clustering and token permutation, while SVG-EAR additionally performs error-aware routing and centroid compensation. In video diffusion models, clustering overhead can be amortized by reusing centroids across successive denoising steps. InfinityStar instead visits each spatial refinement scale only once per clip, limiting such reuse. Consequently, the additional preparation costs can outweigh the attention savings, helping explain the sub-1× end-to-end speedups of these methods in Table 1.

\paragraph{Longer-duration generation (480p/10s).}
OSR with RIQ achieves $1.50\times$/$1.47\times$ end-to-end speedup for T2V/I2V and $5.74\times$ retained-history KV compression, with
27.25/28.13\,dB PSNR (Table~\ref{tab:long-main}). Aggregate VBench and
VBench-I2V scores remain close to their dense references. Appendix~\ref{sec:system-component-ablation} distinguishes persistent history storage from peak inference allocated memory;
Appendix~\ref{sec:attention-quant-config} separates the effects of
attention routing and cache representation.

\begin{table}[!htb]
 \caption{\textbf{Quantitative comparison of T2V and I2V quality and efficiency at 480p/10s.} KV compression is measured relative to OSR's BF16 history
representation, including shared routing statistics.}
 \label{tab:long-main}
 \centering\small
 \setlength{\tabcolsep}{3pt}
 \renewcommand{\arraystretch}{1.08}
 \begin{tabularx}{\textwidth}{@{}lC{.8}C{.9}C{1.1}C{1.6}C{.8}C{1}C{1}C{.8}@{}}
 \toprule
 Method & \shortstack{Time\\(s)$\downarrow$} & Speedup & \shortstack{Global\\density (\%)} & \shortstack{KV compression\\ratio$\uparrow$} & \shortstack{PSNR\\(dB)$\uparrow$} & SSIM$\uparrow$ & LPIPS$\downarrow$ & VB$\uparrow$ \\
 \midrule
 \multicolumn{9}{l}{\textit{T2V}} \\
  Dense & 69.89 & $1.00\times$ & 100.00 & $1.00\times$ & $\infty$ & 1.0000 & 0.0000 & 81.89 \\
 OSR + KIVI & 56.50 & $1.24\times$ & 40.86 & $4.86\times$ & 25.08 & 0.7148 & 0.2096 & 80.97 \\
 OSR + QVG & 52.26 & $1.34\times$ & 40.38 & $\mathbf{6.14}\times$ & 24.79 & 0.6987 & 0.2291 & 80.30 \\
 \rowcolor{oursblue}
 OSR + RIQ & \textbf{46.57} & $\mathbf{1.50}\times$ & 39.10 & $5.74\times$ & \textbf{27.25} & \textbf{0.7895} & \textbf{0.1105} & \textbf{81.68} \\
 \midrule
 \multicolumn{9}{l}{\textit{I2V}} \\
  Dense & 70.22 & $1.00\times$ & 100.00 & $1.00\times$ & $\infty$ & 1.0000 & 0.0000 & 87.30 \\
 OSR + KIVI & 56.32 & $1.25\times$ & 42.73 & $4.86\times$ & 25.25 & 0.7269 & 0.2286 & 82.74 \\
 OSR + QVG & 50.75 & $1.38\times$ & 42.83 & $\mathbf{6.14}\times$ & 24.93 & 0.7086 & 0.2473 & 80.09 \\
 \rowcolor{oursblue}
 OSR + RIQ & \textbf{47.93} & $\mathbf{1.47}\times$ & 42.66 & $5.74\times$ & \textbf{28.13} & \textbf{0.8150} & \textbf{0.1056} & \textbf{87.11} \\
 \bottomrule
 \end{tabularx}
\end{table}

\subsection{Component Evidence}
\label{sec:components}

We test the routing and representation choices motivated by the
residual decomposition through three controlled comparisons. Appendix~\ref{sec:component-protocol} specifies the experiment configurations.

\begin{figure}[!htb]
 \centering
 \includegraphics[width=0.97\textwidth]{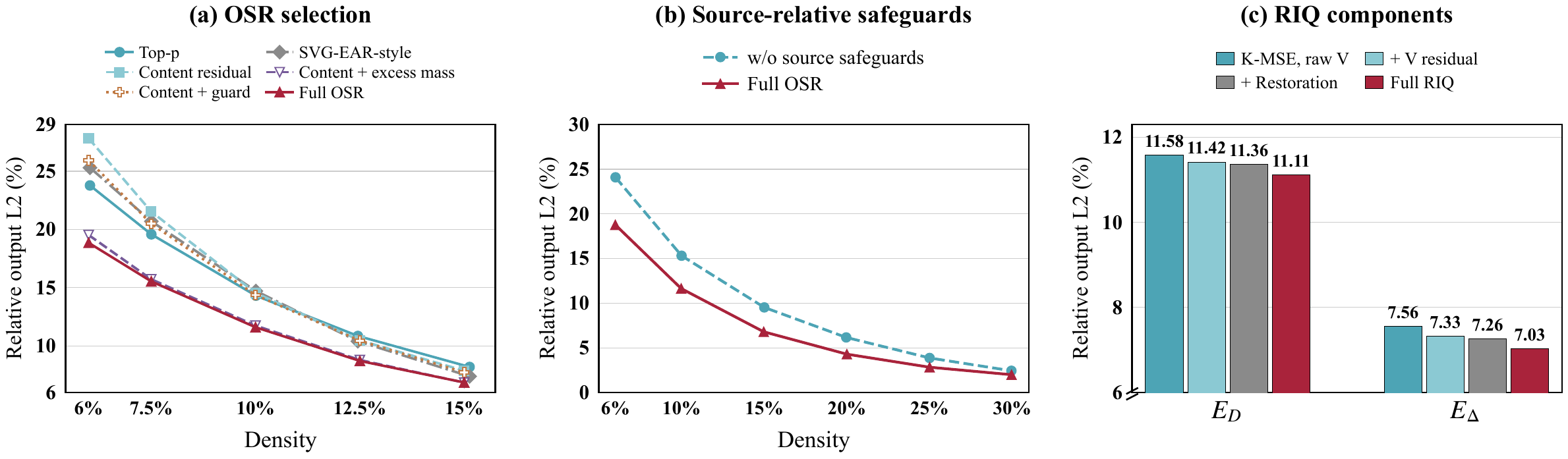}
 \vspace{-2mm}
 \caption{\textbf{Component evidence.}
 (a) Full OSR lowers mean output L2 error at actual retained block densities of 6--15\%.
 Four OSR variants isolate the content, excess-mass, and guard contributions.
 (b) OSR with and without source-relative safeguards at matched aggregate 6--30\% density.
 (c) RIQ representation ablation on 480p/10s T2V
 ($\lambda=1$): $E_\Delta$ and $E_D$ are relative L2 against BF16 OSR
 and dense outputs.}
 \label{fig:component-evidence}
 \vspace{-1mm}
\end{figure}

\paragraph{Correction-aware residual scoring.}
The score in Equation~\ref{eq:osr-risk} augments the content term
with an excess-mass proxy and a mass guard.
With pooled correction fixed, full OSR reduces mean relative L2
error compared with Top-$p$ and fixed-block SVG-EAR-style routing
\citep{zhou2026svgear} across all five low-density targets
(Figure~\ref{fig:component-evidence}(a)).
The content and excess-mass terms derived from the residual decomposition
provide the main error reduction; the mass guard adds protection most
clearly at low density. At 6\% density, adding excess mass to content-only
scoring reduces error from 27.82\% to 19.52\%, and the guard further
reduces it to 18.85\%.

\paragraph{Source-aware residual budgeting.}
\label{sec:source-scope-controls}
We next test whether global residual scores suffice for joint
history/current routing.
At matched retained-block densities and with the residual formulation
and correction fixed, source-aware OSR reduces mean relative output L2 error
by 18.1--30.4\% over global-only budgeting across six density points
from 6\% to 30\% (Figure~\ref{fig:component-evidence}(b)).
This supports accounting for source-relative importance when
allocating token-level computation.

\paragraph{Preserving statistics and residual interactions.}
To test RIQ's mean--residual design, we start from K-MSE fitting
and direct V quantization, then add block-residual V encoding,
block-statistic restoration, and residual-interaction fitting
(Figure~\ref{fig:component-evidence}(c)).
Each step lowers mean $E_D$ and $E_\Delta$.
With the V representation fixed, interaction fitting further reduces
error relative to K-MSE fitting, supporting the use of K--V interactions
beyond elementwise key reconstruction.

\begin{figure}[!htbp]
 \centering
 \includegraphics[width=0.97\textwidth]{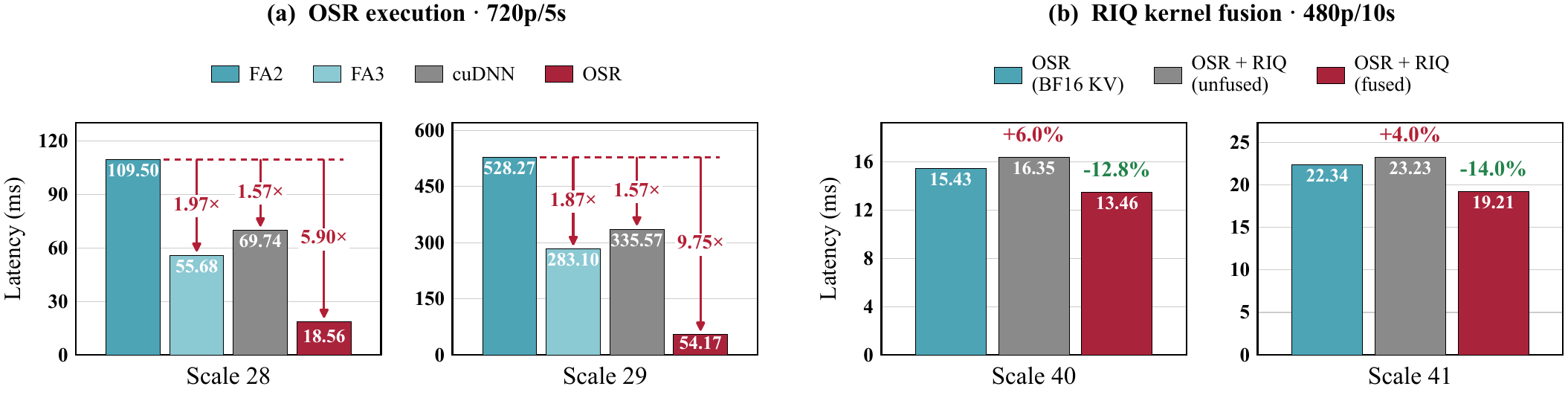}
 \vspace{-1mm}
\caption{\textbf{Kernel performance across scales on H200.}
 (a) 720p/5s: latency; arrows show speedup over FA2
 ($t_{\rm FA2}/t_{\rm method}$).
 (b) 480p/10s: latency of BF16 OSR and RIQ with separate or fused
 decoding/layout preparation; percentages show latency changes relative
 to BF16 OSR.}
 \label{fig:kernel-efficiency}
 \vspace{-1mm}
\end{figure}

\begin{samepage}
\subsection{Kernel Efficiency}
\label{sec:kernel-efficiency}

At scale 29 of 720p/5s, the complete OSR path---block statistics,
residual scoring, route packing, and corrected sparse attention---achieves
$9.75\times$, $5.23\times$, and $6.19\times$ speedups over
FlashAttention-2~\citep{dao2023flashattention2},
FlashAttention-3~\citep{shah2024flashattention3}, and
cuDNN attention~\citep{nvidia2026cudnn}, respectively
(Figure~\ref{fig:kernel-efficiency}(a), scales 28--29).
At scales 40--41 of 480p/10s, fusing RIQ decoding with KV layout preparation
saves 2.89--4.03\,ms per call over separate decoding and reduces operator
latency by 12.8--14.0\% relative to BF16 OSR
(Figure~\ref{fig:kernel-efficiency}(b)).

\par\end{samepage}

\FloatBarrier
\section{Conclusion and Future Work}
\label{sec:conclusion}
We presented ResAR, a residual-centric inference framework for spacetime autoregressive video generation that uses post-correction residuals to guide attention routing (OSR) and history quantization (RIQ). On InfinityStar, OSR achieves up to $1.86\times$ speedup ($2.01\times$ with FFN FP8), while OSR+RIQ achieves up to $1.50\times$ speedup and $5.74\times$ retained-history compression, with generation quality largely preserved.
Our evaluation focuses on InfinityStar, reflecting the limited availability of spacetime autoregressive video backbones. However, the residual-centric formulation is not tied to InfinityStar's specific token layout or scale schedule: OSR relies on blockwise corrected attention under shared softmax normalization, while RIQ additionally assumes reusable historical KV. These conditions suggest broader applicability to architectures with attention bottlenecks and reusable context; future work will investigate this potential across different attention patterns and cache-reuse mechanisms.

\label{layout:main-end}
\clearpage
\section*{AI Use Statement}
Generative AI tools were used to assist with manuscript writing and language polishing, and with layout and visual refinement of selected figures. All technical content, numerical results, and scientific claims were produced and verified by the authors.

\section*{Reproducibility Statement}
Section~\ref{sec:method} presents the methods, with detailed pseudocode
in Appendix~\ref{sec:algorithm-details}.
Section~\ref{sec:protocol} specifies the experimental setup,
while Appendix~\ref{sec:implementation-details} documents baseline
adaptations, system optimizations, efficiency measurement procedures,
and component evaluation protocols, including matched-density
routing comparisons.
Appendix~\ref{sec:mechanism-details} reports supplementary experiments
on system efficiency, parameter sensitivity, complete-video key fitting,
storage-matched KV compression, controlled decoding and execution,
and longer autoregressive continuations.
Appendix~\ref{sec:benchmark-uncertainty} details benchmark score
aggregation and paired bootstrap uncertainty estimation.

\clearpage
\appendix

\section{Algorithm Details}
\label{sec:algorithm-details}

\subsection{OSR}
\label{sec:moment-construction}

Algorithm~\ref{alg:osr} summarizes routing and corrected sparse attention
for one attention call. It combines block summaries with query statistics
to score history and current blocks, then selects low-cost blocks for
pooling under a unit omission budget. Token-level contributions from BF16
or reconstructed history KV are combined with pooled contributions from
the original block means under a shared softmax normalization.

\begin{algorithm}[!htbp]
\caption{OSR: residual-aware routing and corrected sparse attention}
\label{alg:osr}
\small
\begin{algorithmic}[1]
\Require Queries $Q$; text, history, and current KV with native visibility;
block size $B=64$; content-weight parameter $\tau$; mass guard $\gamma$; dispersion coefficient $\kappa$; $\epsilon=10^{-12}$.
\Ensure Corrected sparse attention output $O$ using the available KV representation.
\State Partition eligible visual KV into $\mathcal B_H,\mathcal B_C$;
let $\mathcal E$ contain non-sparsified text and protected tails.
\State Obtain original block means, counts, and $(W_b,U_b,\lambda_b)$
using Equation~\ref{eq:osr-moments}; reuse cached history summaries.
\For{each query head and query block}
  \State Compute mean $\bar q$ and diagonal variance $\sigma_q^2$ of
  $Q/\sqrt d$, pooling CFG branches for their shared route.
  \State Compute $r_b$ for each candidate block.
  \For{each nonempty domain $\mathcal D\in
  \{\text{all visible context},\mathcal B_H,\mathcal B_C\}$}
    \State Compute $O_0^{\mathcal D},\bar p_b^{\mathcal D}$
    by Equation~\ref{eq:osr-domain}.
    \State Compute $A_b^{\mathcal D},B_b^{\mathcal D}$ using that domain's anchor and mass.
    \State $\widetilde\rho_b^{\mathcal D}\gets
    A_b^{\mathcal D}/\tau+B_b^{\mathcal D}+\gamma\bar p_b^{\mathcal D}$.
  \EndFor
  \State $\widetilde c_b\gets\max(\widetilde\rho_b^{\mathrm{global}},\widetilde\rho_b^{s(b)})$
  for $b\in\mathcal B_H\cup\mathcal B_C$.
  \State Bin $\widetilde c_b$ into 256 ordered logarithmic bins.
  \State Set normalized omission budget to $1$.
  \State $\mathcal U\gets$ blocks in the lowest complete bins satisfying
  $\sum_{b\in\mathcal U}\widetilde c_b\le1$.
  \State Scan the next bin in native block order; add blocks while their
  cost fits $1-\sum_{b\in\mathcal U}\widetilde c_b$.
  \State Remove the highest-cost block and other mandatory retained blocks
  from $\mathcal U$;
  $\mathcal S\gets(\mathcal B_H\cup\mathcal B_C)\setminus\mathcal U$.
  \State Pack the shared route $\mathcal S$ for token-level attention.
  \For{each query $Q_i$ and CFG branch}
    \State $q\gets Q_i/\sqrt d$;
    $\mathcal T\gets\mathcal E\cup\operatorname{tokens}(\mathcal S)$.
    \State Obtain $K_j^{\rm read},V_j^{\rm read}$ for $j\in\mathcal T$:
    BF16 KV, or Algorithm~\ref{alg:riq}'s sparse view for compressed history.
    \State $Z\gets\sum_{j\in\mathcal T}e^{q^\top K_j^{\rm read}}
    +\sum_{b\in\mathcal U}n_b e^{q^\top\bar K_b}$.
    \State $N\gets\sum_{j\in\mathcal T}e^{q^\top K_j^{\rm read}}V_j^{\rm read}
    +\sum_{b\in\mathcal U}n_b e^{q^\top\bar K_b}\bar V_b$.
    \State $O_i\gets N/Z$.
  \EndFor
\EndFor
\State \Return $O$.
\end{algorithmic}
\end{algorithm}

\subsection{RIQ}
\label{sec:quant-fit-details}

Algorithm~\ref{alg:riq} separates one-time history encoding from cache
reads. Encoding stores original block summaries and packed INT2 codes,
fitting key scales against the original value residuals as in
Equation~\ref{eq:riq-interaction}. Reads reconstruct KV using the stored
block means and value RMS. Dense and sparse reads share codes but use
reconstruction-oriented and interaction-fitted key scales, respectively.

\begin{algorithm}[!htbp]
\caption{RIQ: INT2 history encoding and reconstruction}
\label{alg:riq}
\small
\begin{algorithmic}[1]
\Require Historical KV to cache; $B=64$; channel group size $G=64$;
regularization weight $\lambda=1$; numerical stabilizer $\epsilon$.
\Ensure Packed history with original summaries and dense/sparse read views.
\Statex \Call{AffineFit}{} is specified in Algorithm~\ref{alg:riq-affine}.
\Function{WriteRIQ}{$K,V$}
  \For{each complete $B$-token history block and KV head}
    \State Compute original means $\mu_K,\mu_V$ and OSR moments;
    store means in BF16 and retain the original routing header.
    \State $R_K\gets K-\mathbf1\operatorname{mean}_i(K_i)^\top$;
    $R_V\gets V-\mathbf1\operatorname{mean}_i(V_i)^\top$ in FP32.
    \State $r_V\gets\operatorname{FP16}
    (\sqrt{\max(\operatorname{mean}_{i,c}V_{ic}^2-
    \operatorname{mean}_c\mu_{V,c}^2,0)})$.
    \State $(C_K,a_K,z_K)\gets$ \Call{AffineFit}
    {$K,\{1/8,3/8,5/8,7/8\},3$} per channel over $B$ tokens.
    \State $T\gets C_K-\mathbf1\operatorname{mean}_i(C_{K,i})^\top$;
    $s_{\rm old}\gets a_K/4$.
    \State Fit and clip $s$ by Equation~\ref{eq:riq-scale-fit}
    using $T,R_K$, original $R_V$, and $\lambda$.
    \State $a_{\rm dense}\gets a_K$;
    $a_{\rm sparse}\gets\operatorname{FP16}(4s)$.
    \State $X_V\gets\operatorname{BF16}(V-\mathbf1\mu_V^\top)$.
    \State $(C_V,s_V,z_V)\gets$ \Call{AffineFit}{$X_V,\{0,1,2,3\},3$}
    per token over $G$ channels.
    \State Pack $C_K,C_V$ with four 2-bit codes per byte:
    $P_j=\sum_{r=0}^3 C_{4j+r}\,2^{2r}$.
    \State Store $P_K,P_V,a_{\rm dense},a_{\rm sparse},s_V,z_V,r_V$
    and the shared header; discard temporary $z_K,T,R_K,R_V$.
  \EndFor
  \State Keep text, current KV, and incomplete/protected tails in BF16.
  \State \Return Packed history and headers.
\EndFunction
\Function{ReadRIQ}{$\text{packed block},\text{view}$}
  \State Unpack $C_K,C_V$;
  $T\gets C_K-\mathbf1\operatorname{mean}_i(C_{K,i})^\top$.
  \State $a\gets a_{\rm sparse}$ for corrected sparse attention;
  otherwise $a\gets a_{\rm dense}$.
  \State $\widehat K\gets\mathbf1\mu_K^\top+T\operatorname{diag}(a/4)$.
  \State $\widetilde R_{V,ic}\gets z_{V,i,g(c)}+s_{V,i,g(c)}C_{V,ic}$
  for each token $i$ and channel $c$ in group $g(c)$.
  \State $R_V^{\rm ctr}\gets\widetilde R_V-
  \mathbf1\operatorname{mean}_i(\widetilde R_{V,i})^\top$;
  $\widetilde r_V^2\gets\operatorname{mean}_{i,c}(R_{V,ic}^{\rm ctr})^2$.
  \State $\widehat V\gets\mathbf1\mu_V^\top+
  r_V R_V^{\rm ctr}/\sqrt{\widetilde r_V^2+\epsilon}$.
  \State \Return $\operatorname{BF16}(\widehat K),
  \operatorname{BF16}(\widehat V)$; retain the original correction header.
\EndFunction
\end{algorithmic}
\end{algorithm}

Algorithm~\ref{alg:riq-affine} gives the per-group affine quantizer used
for both K and V. It alternates code assignment with least-squares scale
and offset fitting, then reassigns codes using the stored FP16 parameters.

\begin{algorithm}[!htbp]
\caption{RIQ affine-fitting subroutine (per quantization group)}
\label{alg:riq-affine}
\small
\begin{algorithmic}[1]
\Require Group $X$; levels $L=\{1/8,3/8,5/8,7/8\}$ for K or
$L=\{0,1,2,3\}$ for V; iteration count $J=3$.
\Ensure Integer indices $C$ and stored FP16 affine parameters $(a,z)$.
\Function{AffineFit}{$X,L,J$}
  \State $X\gets\operatorname{FP32}(X)$;
  $z\gets\min X$; $a\gets\max(\max X-\min X,10^{-8})$.
  \If{$L=\{0,1,2,3\}$}
    \State $a\gets a/3$.
  \EndIf
  \For{$j=1,\ldots,J$}
    \State $C_i\gets\arg\min_{k\in\{0,1,2,3\}}
    |X_i-(z+aL_k)|$; $y_i\gets L_{C_i}$.
    \State $a'\gets\operatorname{Cov}(X,y)/
    \max(\operatorname{Var}(y),10^{-8})$.
    \If{$\operatorname{Var}(y)>10^{-8}$ and $|a'|>10^{-8}$}
      \State $a\gets a'$;
      $z\gets\operatorname{mean}(X)-a\operatorname{mean}(y)$.
    \EndIf
  \EndFor
  \State $z\gets\operatorname{FP16}(z)$;
  $a\gets\max(\operatorname{FP16}(a),2^{-24})$.
  \State Reassign $C_i\gets\arg\min_{k\in\{0,1,2,3\}}
  |X_i-(z+aL_k)|$ using stored parameters.
  \State \Return $(C,a,z)$.
\EndFunction
\end{algorithmic}
\end{algorithm}

\FloatBarrier
\section{Implementation and Baseline Details}
\label{sec:implementation-details}

This section supplements the configurations in Section~\ref{sec:protocol}:
efficiency measurements, common System optimizations, sparse-attention
adaptations, the FastSTAR reimplementation, and history-quantization baselines.

\subsection{Efficiency Measurement Protocol}
\label{sec:measurement-protocol}

\paragraph{Global attention density.}
For each native attention call $c$, let $P_c^{\mathrm{native}}$ count
query--key token pairs under InfinityStar's native visibility, and
$P_c^{\mathrm{token}}$ count those retained for token-level computation.
We report
\begin{equation*}
D_{\mathrm{global}}=100\times
\frac{\sum_c P_c^{\mathrm{token}}}{\sum_c P_c^{\mathrm{native}}}\;\%.
\end{equation*}
Counts include batch/CFG branches and query heads, valid token lengths,
all executed scales, layers, and native repetitions. The sums aggregate
calls in the density-diagnostic runs, rather than averaging per-call
percentages. Unmodified calls contribute full native work; dense text,
history where unsparsified, and protected tails remain in both counts.
For token pruning, the numerator uses the reduced executed query/key
lengths, while the denominator uses the unpruned native lengths.
Pooled-correction proxy interactions and routing/statistics computation
are excluded from this token-pair ratio, but their execution time is
included in latency. Global density therefore differs from eligible-block
retention in the component studies and is not a total-FLOP ratio.

\paragraph{End-to-end latency.}
A synchronized wall-clock timer surrounds the generation call, starting
before prompt encoding (and I2V conditioning preparation) and ending
after decoded frames are returned. It includes text tokenization and
encoding, I2V image transformation and VAE conditioning encoding,
autoregressive generation, routing, token-level attention and pooled
correction, KV encoding/decoding, and VAE decoding/postprocessing.
CPU--GPU transfers performed within this call, including runtime
model paging and conditioning transfers, are included. Model loading,
one-time setup, and any VAE offloading performed before the timer are
excluded, as are input-file loading, final frame transfer to the host,
video serialization, and quality evaluation.

\paragraph{Timing procedure.}
Each generation worker performs one full-shape warm-up before measured
requests and reuses the loaded model. Warm-up time is excluded, and
prompt-dependent sparse state is reset where required. We synchronize
the GPU immediately before starting and after completing each timed
call. Each evaluated input/configuration receives one measured generation;
reported latency is the arithmetic mean of these request times, not the
minimum or median of repeated trials on the same input. Speedup is the
corresponding Dense mean divided by the method mean.
Route-density logging and per-attention timing instrumentation are
disabled in latency runs. Density and operator-level profiles are
collected separately, so their diagnostic overhead is not charged to
end-to-end timing.

\subsection{Common System Optimizations}
\label{sec:system-support}

All accelerated comparison methods use the same common System optimizations.
GQA-aware attention consumes the native KV-head layout without materializing
copies for each query head. To limit activation memory, FFNs run in
8,192-token chunks and standalone RMS normalization in 16,384-token chunks.
The post-attention sequence---residual addition, RMS normalization, FFN,
and the second residual addition---is also executed within one
8,192-token chunk at a time, avoiding full-sequence intermediate tensors
between these operations. 

KV entries are released once the native scale schedule no longer requires
them; history that remains visible to later attention is retained.
The VAE decoder is offloaded from the GPU during autoregressive generation
and brought back for tiled BF16 decoding. Together, these changes reduce
unnecessary copies, temporary activations, and overlapping memory residency,
with minimal impact on generation quality and end-to-end latency.
Appendix~\ref{sec:system-component-ablation} reports their combined effect.

\paragraph{Optional FFN FP8.}
Only rows marked OSR + FP8 enable this additional optimization.
At 720p/5s scales 27--29, all three SwiGLU projections---gate, up, and
down---use NVIDIA Transformer Engine's E4M3 block-scaled FP8 GEMMs.
The recipe uses one-dimensional activation blocks, two-dimensional weight
blocks, and FP32 scaling factors. Activations are quantized at runtime;
the projections return BF16 tensors for the activation, gating, and
residual operations. Earlier scales use BF16 FFNs, and their original
weights are retained across generations. Attention and KV remain BF16
in these 720p/5s runs. The FP8 option uses the same OSR routing policy
and is separate from the common System optimizations above.

\subsection{Sparse Attention Baselines on InfinityStar}
\label{sec:comparison-details}
\label{sec:additional-baselines}

\paragraph{Shared adaptation.}
At 720p/5s, PISA, Sol-Attn, and SVG2 sparsify current visual KV at
scales 27--29; earlier scales, history, and text remain dense.
We preserve each method's selector and correction, adapt the native GQA
layout, and merge sparse current attention with dense history/text using
log-sum-exp normalization. All three use BF16 KV and FFNs.
Keeping history dense preserves their original current-grid selection
and execution optimizations without adding a cross-source routing policy.
History still participates through the dense attention branch; it is not
ignored.

\paragraph{PISA.}
We retain PISA's HYD selector and correction~\citep{li2026pisa},
with default density parameter $d=0.017$.

\paragraph{Sol-Attn.}
We use the upstream selector, online routing, and zeroth-order
correction~\citep{li2026solattn}, with $\tau_{\mathrm{Sol}}=1.7$,
diagonal thresholding, and one KV split.

\paragraph{SVG2.}
We retain per-head clustering, semantic permutation, and the FlashInfer
executor~\citep{yang2025sparsevideogen2}, using 300/1,000 query/key
clusters, top-$p=0.20$, and a 0.10 minimum cluster-retention ratio.
Layer 0 remains dense. K-means uses 50 initial and two reuse iterations;
centroids are cached separately for each layer and scale.
Timing includes clustering and layout transformations.

\paragraph{SVG-EAR.}
We adapt SVG-EAR with semantic
clustering, token permutation, error-aware selection, and centroid
correction. Both T2V and I2V use 300 query clusters and 1,000 key
clusters. Centroid states are maintained
separately for each layer and scale.
Selection uses a centroid-attention top-$p$ budget with $p=0.20$,
a minimum key-cluster retention ratio of $0.05$, and an
error-per-area score with exponent $\gamma_{\mathrm{EAR}}=1$.
The implementation additionally uses a $0.10$ minimum cluster
fraction when constructing the reference area budget.
Unlike this full adapted pipeline, the SVG-EAR-style selector in
Figure~\ref{fig:component-evidence}(a) omits semantic clustering
and permutation to isolate routing behavior.

\paragraph{SparSTAR.}
We use the released sparse-attention implementation of
SparSTAR~\citep{lee2026sparstar}, with retained densities
0.625, 0.1875, 0.1875, and 0.09375 at scales 26--29, respectively.
Earlier scales remain dense.

\subsection{FastSTAR Reimplementation and Configuration}
\label{sec:faststar-details}
We reimplement FastSTAR from its paper~\citep{yune2026faststar}, as official
code was unavailable at the time of our experiments. The main-table rows
use the pruning schedule $(0.2,0.3,0.4,0.55)$. The diagnostic mean token 
retention is 64.70\% (35.30\% token pruning). The main table reports global
QK retention, including protected regions and sources, rather than the selector's token-pruning fraction.

\subsection{Quantization Baselines on the Same OSR Policy}
\label{sec:quant-experiment-details}

The 480p/10s comparison fixes OSR at scales 27 and 39--41 and compresses
only the large history cache written at scale 27. All codecs retain the
original shared OSR statistics.

KIVI~\citep{liu2024kivi} uses INT2 with
32-element groups and a residual length of 128, retaining its native K
prefill grouping, the latest 128 V tokens in BF16, and the exact tails
required by OSR. QVG~\citep{xi2026quantvideogen} uses native single-stage
INT2 product/residual quantization with 256 centroids, two fitting
iterations, 64-token blocks, and FP8 scales; its clustering random state
is isolated from generation. Neither baseline receives RIQ's mean/RMS
restoration.
Appendix~\ref{sec:storage-matched-qvg} additionally evaluates
S2/C128/K32/V32, a QVG configuration with retained-history storage
matched to RIQ, alongside the original configuration.

Both codecs use the common OSR executor and reconstruct the full history
before attention. RIQ instead uses the fused decoding and layout
preparation described in Section~\ref{sec:kernel-efficiency}. The comparison
therefore measures codec fidelity and deployed system efficiency.
Appendix~\ref{sec:matched-execution} additionally controls the decoded
layout and OSR executor, with fusion reported as a separate arm.

\subsection{Component Evaluation Details}
\label{sec:component-protocol}

\paragraph{OSR selection and source-aware budgeting.}
Figures~\ref{fig:component-evidence}(a,b) use six diagnostic 720p/5s T2V
inputs, scales 27--29, and zero-based layers 5/11/17/23/29/35
(144 calls, including native repetitions). Each call evaluates 16
stratified complete 64-token query blocks, all heads and both CFG
branches, against full BF16 KV. All variants share pooled correction,
protected text/tails, and output normalization. Panel (a) compares content-only $A$, content plus excess mass $A+B$,
content plus guard $A+G$, and full $A+B+G$, together with Top-$p$
and a fixed-block SVG-EAR-style control
without semantic clustering or permutation; it does not reproduce the
complete SVG-EAR system; Table~\ref{tab:short-main} separately includes
the full adapted system. Panel (b) holds the full OSR score fixed and
removes only source-relative safeguards.
We scan each method's native $p$ or $\tau$ using aggregate retained-block
density alone and freeze parameters before evaluating errors. Density
excludes protected text and tails, unlike main-table global QK density.
Relative output L2 is $\|O-O_D\|_F/\|O_D\|_F$, aggregated equally over
repetitions within layer--scale cells, then layers, scales, and inputs.

\paragraph{RIQ representation controls.}
Figure~\ref{fig:component-evidence}(c) uses 12 confirmation T2V inputs,
disjoint from the sensitivity inputs used to choose $\lambda$ in
Table~\ref{tab:riq-lambda-scan}. After that scan selects $\lambda=1$,
we freeze it for this representation ablation. Each input contributes
30 native 480p/10s calls at layers $\{0,9,18,27,35\}$ and scales
$\{39,40,41\}$, with eight evenly spaced complete query blocks per call,
full KV, all heads, and both CFG branches. Diagnostics share a BF16-cache
OSR trajectory and do not feed their outputs back into generation.
The four controls successively use direct V quantization, residual V
encoding, K/V mean and V-residual RMS restoration, and interaction-fitted
K scales. The affine family, three fitting iterations, original routing
and correction summaries, and OSR masks are fixed; V codes change only
when switching from direct to residual encoding. The first three controls
share K-MSE scales, and the last two share restored V. Restoration changes
decoded tokens, not the original statistics used for the fixed routes.
We report
\begin{equation*}
E_\Delta=\frac{\|O_Q-O_B\|_F}{\|O_B\|_F},
\qquad E_D=\frac{\|O_Q-O_D\|_F}{\|O_D\|_F},
\end{equation*}
where $O_B$, $O_Q$, and $O_D$ are BF16 OSR, quantized OSR, and dense
outputs on the same Q/K/V. Errors use the same hierarchical averaging
as the sensitivity scan.

\FloatBarrier
\section{Supplementary Experiments}
\label{sec:mechanism-details}

These experiments extend the main results and component controls in
Sections~\ref{sec:main-results}--\ref{sec:kernel-efficiency}. We isolate
System and memory effects, examine current-only routing and RIQ regularization,
compare attention--quantization configurations, and report speed--quality
trade-offs and benchmark uncertainty.
Additional subsections report complete-video key-fitting controls,
storage-matched QVG, controlled decoding/execution timings, and
25-second autoregressive continuation.

\subsection{System Ablation and Memory Breakdown}
\label{sec:system-component-ablation}

We isolate the common optimizations described in
Appendix~\ref{sec:system-support}.
Table~\ref{tab:system-control} evaluates the common optimizations in
Appendix~\ref{sec:system-support} with dense attention and BF16 KV/FFNs,
using the same inputs and generation settings as Dense.

\begin{table}[!htbp]
 \caption{\textbf{Effect of common System optimizations on H200.}
 Time and peak-memory deltas are System minus Dense; parentheses show
 memory changes relative to Dense. PSNR, SSIM, and LPIPS measure fidelity
 to Dense videos. $\Delta$VB is a percentage of the 100-point maximum.}
 \label{tab:system-control}
 \centering\small
 \setlength{\tabcolsep}{2pt}
 \begin{tabular*}{\textwidth}{@{\extracolsep{\fill}}lrrrrrr@{}}
 \toprule
 Workload & \shortstack{$\Delta$Time\\(s)$\downarrow$} & \shortstack{$\Delta$Peak\\(GiB / \%)$\downarrow$} & \shortstack{PSNR\\(dB)$\uparrow$} & SSIM$\uparrow$ & LPIPS$\downarrow$ & $\Delta$VB$\uparrow$ \\
 \midrule
 720p/5s T2V & $-0.07$ & \shortstack{$-28.64$\\$(-49.1\%)$} & 40.00 & 0.9655 & 0.0184 & $+0.059\%$ \\
 720p/5s I2V & $-1.00$ & \shortstack{$-28.59$\\$(-49.0\%)$} & 39.23 & 0.9671 & 0.0151 & $-0.025\%$ \\
 480p/10s T2V & $-1.11$ & \shortstack{$-12.38$\\$(-27.4\%)$} & 38.10 & 0.9646 & 0.0131 & $+0.002\%$ \\
 480p/10s I2V & $-0.78$ & \shortstack{$-12.38$\\$(-27.4\%)$} & 39.02 & 0.9685 & 0.0131 & $-0.018\%$ \\
 \bottomrule
 \end{tabular*}
\end{table}

\paragraph{History storage and inference memory.}
Table~\ref{tab:memory-decomposition} separates retained history from
whole-inference memory. System reduces total memory without compressing
history; OSR keeps BF16 history with routing statistics, while RIQ
compresses this persistent representation. The $5.74\times$ KV compression
ratio uses OSR's BF16-history reference, including its shared statistics
(8.9071/1.5507\,GiB), rather than Native Dense's 8.73\,GiB of KV tensors
alone. Together, these optimizations reduce peak inference allocated memory
from 45.20 to 26.60\,GiB ($41.1\%$).
This reduction reflects both common System optimizations and
persistent-history compression.
\begin{table}[!htb]
\centering\small
\caption{\textbf{Memory breakdown at 480p/10s T2V on H200 (GiB).}
Retained history includes Clip~1 visual KV and persistent metadata,
excluding text/current KV; BF16-only storage is calculated from tensor
shapes. Overall peak is inference allocated memory, excluding loading
and warm-up. RIQ uses $\lambda=1$.}
\label{tab:memory-decomposition}
\setlength{\tabcolsep}{4pt}
\begin{tabular*}{\textwidth}{@{\extracolsep{\fill}}lcc@{}}
\toprule
Configuration & \shortstack{Retained\\history} & \shortstack{Overall peak\\allocated memory} \\
\midrule
Native Dense & 8.73 & 45.20 \\
System + dense attention & 8.73 & 32.82 \\
OSR + BF16 history & 8.91 & 33.96 \\
OSR + RIQ & 1.55 & 26.60 \\
\bottomrule
\end{tabular*}
\end{table}

\subsection{Current-only Attention Control}
\label{sec:current-only-control}
To control for sparse-source scope in Table~\ref{tab:short-main},
we evaluate OSR on 720p/5s T2V with only current visual KV sparsified,
keeping history dense as in our PISA, Sol-Attn, and SVG2 adaptations.
This configuration achieves $1.85\times$ speedup, compared with
$1.86\times$ when history is also sparsified
(30.57 versus 30.35\,s; Table~\ref{tab:current-only-control}).
History sparsification therefore contributes little additional
acceleration in this short-video setting.
\begin{table}[!htb]
\centering\small
\caption{\textbf{Current-only sparse attention at 720p/5s T2V.}
The first four methods sparsify current visual KV at scales 27--29 while
keeping history and text dense. All share System optimizations and BF16
KV/FFNs. OSR (current-only) uses $\tau=1.6$, $\gamma=0.3$, and 64-token
blocks. The last row is the default history-and-current OSR for reference.
Density is global attention density; configurations retain their native
parameters rather than matching density. Speedup and fidelity use Native
Dense as the reference. Main-table rows are repeated for comparison.}
\label{tab:current-only-control}
\setlength{\tabcolsep}{3pt}
\begin{tabular*}{\textwidth}{@{\extracolsep{\fill}}lccccccc@{}}
\toprule
Method & Time (s)$\downarrow$ & Speedup$\uparrow$ & Density (\%) & PSNR$\uparrow$ & SSIM$\uparrow$ & LPIPS$\downarrow$ & VBench$\uparrow$ \\
\midrule
PISA & 33.64 & $1.68\times$ & 23.30 & 30.36 & 0.8817 & 0.0696 & 84.09 \\
Sol-Attn & 33.34 & $1.69\times$ & 23.95 & 29.80 & 0.8714 & 0.0771 & 83.99 \\
SVG2 & 81.80 & $0.69\times$ & 27.73 & 30.88 & 0.8841 & 0.0678 & 84.03 \\
OSR (current-only) & 30.57 & $1.85\times$ & 23.20 & 31.26 & 0.8921 & 0.0625 & 84.71 \\
\midrule
OSR & 30.35 & $1.86\times$ & 19.45 & 32.31 & 0.9056 & 0.0537 & 84.82 \\
\bottomrule
\end{tabular*}
\end{table}

\subsection{OSR Parameter Sensitivity}
\label{sec:osr-parameter-sensitivity}

\paragraph{Protocol.}
We vary the mass-guard weight $\gamma\in\{0,0.15,0.3,0.6\}$ at
$\kappa=0.5$, and the pooled-mass dispersion coefficient
$\kappa\in\{0,0.25,0.5,1\}$ at $\gamma=0.3$.
All seven settings use the same scoring formulation,
source-aware budgeting, pooled correction, and protected text/tails.
We reuse six diagnostic 720p/5s T2V inputs and 96 dense-trajectory calls:
scales 27--29, zero-based layers $\{0,1,18,35\}$, including native
repetitions, with six evenly spaced complete 64-token query blocks per
call, all heads, both CFG branches, and full KV.
All configurations use identical Q/K/V. Relative output L2 is averaged
over repetitions within each layer--scale cell, then layers, scales,
and inputs with equal weights at each level.

\paragraph{Parameter sensitivity.}
With $\tau=1.6$ fixed, increasing either $\gamma$ or $\kappa$
makes routing more conservative, retaining more blocks and reducing
attention-output error
(Table~\ref{tab:osr-parameter-sensitivity}).
These parameters therefore control the trade-off between token-level
computation and approximation fidelity.
We use $(\gamma,\kappa)=(0.3,0.5)$ as a moderate operating point
throughout the main experiments, yielding $12.65\%$ eligible-block
density and $12.116\%$ relative output error on this diagnostic set.

\begin{table}[!htbp]
\centering\small
\caption{\textbf{Sensitivity to OSR routing parameters.}
One-factor sweeps around $(\gamma,\kappa)=(0.3,0.5)$ with
$\tau=1.6$ fixed.
Density measures eligible-block retention, excluding protected
text/tails and full-video dense calls.
L2 denotes relative attention-output error.
Results use six diagnostic T2V inputs and 96 attention calls;
Appendix~\ref{sec:osr-parameter-sensitivity} specifies sampling.
Bold parameters indicate the deployed default.}
\label{tab:osr-parameter-sensitivity}
\setlength{\tabcolsep}{6pt}
\begin{tabular}{cccc}
\toprule
$\gamma$ & $\kappa$ & Density (\%) & L2 (\%)$\downarrow$ \\
\midrule
0 & 0.5 & 10.72 & 15.303 \\
0.15 & 0.5 & 11.79 & 13.305 \\
\textbf{0.3} & \textbf{0.5} & 12.65 & 12.116 \\
0.6 & 0.5 & 14.12 & 10.625 \\
0.3 & 0 & 1.93 & 27.607 \\
0.3 & 0.25 & 7.56 & 16.374 \\
0.3 & 1 & 21.75 & 7.368 \\
\bottomrule
\end{tabular}
\end{table}

\subsection{RIQ Regularization Sensitivity}
\label{sec:riq-sensitivity}

\paragraph{Protocol.}
We use 12 sensitivity inputs per task, excluding the earlier RIQ
development inputs. The scan evaluates
$\lambda\in\{0.1,0.3,1,3,10,30\}$ against 
K-MSE fitting. All variants share integer K codes, block-residual V,
original block statistics, and fixed OSR routes; only K scales change.
We measure 30 native attention calls per input at layers
$\{0,9,18,27,35\}$ and scales $\{39,40,41\}$, sampling eight complete
query blocks per call. Errors are averaged over repetitions within each
layer--scale cell, then equally over layers, scales, and inputs.

\paragraph{K-MSE fitting control.}
K-MSE fits each key channel's scale to minimize
$\|T\operatorname{diag}(s)-R_K\|_F^2$ with the INT2 codes fixed.
Its solution is $s_c^{\rm MSE}=t_c^\top r_{K,c}/
\max(t_c^\top t_c,\epsilon)$, clipped to the same
$[0.5s_{{\rm old},c},1.5s_{{\rm old},c}]$ interval as RIQ.
This is the reconstruction-only counterpart of
Equation~\ref{eq:riq-interaction}: it removes the interaction term while
retaining the same V representation, original summaries, and routes.

\paragraph{Sensitivity.}
Table~\ref{tab:riq-lambda-scan} shows that $\lambda=1$ minimizes
the equally weighted T2V/I2V mean $E_\Delta$ (6.9539\%) among tested
values. We select this value on the sensitivity inputs and keep it
fixed for the progressive comparison in Figure~\ref{fig:component-evidence}(c),
which uses 12 disjoint T2V confirmation inputs. The table reports
parameter selection, whereas the figure evaluates the representation
components after selection; their absolute errors are not directly
interchangeable.

\begin{table}[!htbp]
 \caption{\textbf{RIQ regularization sensitivity.}
 Relative output L2 errors (\%) on 12 sensitivity inputs per task.
 Avg. is the equally weighted T2V/I2V mean of $E_\Delta$, used to select
 $\lambda=1$. K-MSE is fixed-code, reconstruction-only K-scale fitting
 with the same clipping rule (Appendix~\ref{sec:riq-sensitivity}).
 Figure~\ref{fig:component-evidence}(c) instead uses disjoint confirmation
 inputs with $\lambda=1$ fixed; the error definitions are shared.}
 \label{tab:riq-lambda-scan}
 \centering\small
 \setlength{\tabcolsep}{3pt}
 \begin{tabular*}{\textwidth}{@{\extracolsep{\fill}}lrrrrr@{}}
 \toprule
 & \multicolumn{3}{c}{$E_\Delta$ (\%)$\downarrow$} & \multicolumn{2}{c}{$E_D$ (\%)$\downarrow$} \\
 \cmidrule(lr){2-4}\cmidrule(l){5-6}
 K-scale fit & T2V & I2V & Avg. & T2V & I2V \\
 \midrule
 K-MSE fit & 7.2818 & 7.0453 & 7.1635 & 11.3991 & 11.3890 \\
 $\lambda=0.1$ & 7.0938 & 7.0061 & 7.0499 & 11.1290 & 11.2206 \\
 $\lambda=0.3$ & 7.0450 & 6.9555 & 7.0002 & 11.1162 & 11.2029 \\
 $\lambda=1$ & 7.0308 & 6.8770 & \textbf{6.9539} & 11.1329 & 11.1908 \\
 $\lambda=3$ & 7.0827 & 6.8762 & 6.9795 & 11.1983 & 11.2257 \\
 $\lambda=10$ & 7.1777 & 6.9439 & 7.0608 & 11.2950 & 11.2979 \\
 $\lambda=30$ & 7.2348 & 7.0015 & 7.1182 & 11.3548 & 11.3489 \\
 \bottomrule
 \end{tabular*}

\end{table}

\begingroup

\subsection{Complete-Video Key-Fitting Ablation}
\label{sec:complete-video-fitting}

We compare K-MSE fitting and interaction fitting on complete 480p/10s T2V generation (Table~\ref{tab:complete-video-fitting}). Both variants use identical INT2 codes, V residual representations and restoration, original block summaries, OSR policy, execution kernels, and paired generation seeds. Only the key-scale fitting objective differs. Each method performs complete autoregressive generation with its own feedback trajectory.

We define the paired difference as $\Delta=\mathrm{Interaction}-\mathrm{K\text{-}MSE}$
and report its 95\% confidence interval for each metric. Positive differences
favor Interaction for VBench, PSNR, and SSIM; negative differences favor
Interaction for LPIPS.

\paragraph{Interpretation.}
Table~\ref{tab:complete-video-fitting} and
Figure~\ref{fig:component-evidence}(c) measure different quantities.
Figure~\ref{fig:component-evidence}(c) reports per-call attention-output
error relative to BF16 OSR on a fixed BF16-OSR trajectory: queries and KV
are taken from that trajectory, and approximated outputs are not fed back.
Under this protocol, interaction fitting reduces $E_\Delta$ modestly,
from approximately 7.26\% with K-MSE to 7.03\%.
In complete generation, the fitted history is repeatedly accessed across
layers at scales 39--41. Attention errors can propagate through subsequent
layers, scale-conditioned generation, and autoregressive feedback.
This provides a plausible explanation for why local errors and final-video
fidelity differences need not scale proportionally, although we do not
measure this amplification directly.

Although K-MSE provides a principled reconstruction baseline, it does not
directly minimize attention-operator distortion. As discussed in
Section~\ref{sec:riq}, key reconstruction error bounds perturbations of
both the K--V cross-moment and the key covariance, but these bounds do not
distinguish key errors with different effects on the cross-moment.
Interaction fitting addresses this limitation by weighting key errors
through the value-residual Gram matrix, while retaining reconstruction
regularization to indirectly constrain covariance perturbations.
The local improvement in Figure~\ref{fig:component-evidence}(c) therefore
reflects a more targeted fitting objective, whose effect is further
evaluated through complete autoregressive generation in
Table~\ref{tab:complete-video-fitting}.

\begin{table}[!htb]
\centering\small
\caption{\textbf{Complete-video key-fitting comparison at 480p/10s (T2V).}
$\Delta$ denotes Interaction minus K-MSE; VBench differences are in points
on the 0--100 scale.}
\label{tab:complete-video-fitting}
\setlength{\tabcolsep}{4pt}
\begin{tabular*}{\textwidth}{@{\extracolsep{\fill}}lcccc@{}}
\toprule
Method & VBench$\uparrow$ & PSNR (dB)$\uparrow$ & SSIM$\uparrow$ & LPIPS$\downarrow$ \\
\midrule
Interaction & \textbf{81.68} & \textbf{27.25} & \textbf{0.7895} & \textbf{0.1105} \\
K-MSE & 80.57 & 25.14 & 0.7203 & 0.1957 \\
\midrule
Paired $\Delta$ & $+1.11$ & $+2.11$ & $+0.0692$ & $-0.0852$ \\

95\% CI of $\Delta$ & \textit{[-0.9081, +1.4471]} & \textit{[+1.9479, +2.3996]} & \textit{[+0.063075, +0.079803]} & \textit{[-0.091517, -0.079833]} \\
\bottomrule
\end{tabular*}
\end{table}

\par\endgroup

\subsection{Attention--Quantization Configuration Ablation}
\label{sec:attention-quant-config}

Table~\ref{tab:attention-quant-config} crosses System (dense attention) and OSR
with four history-cache representations. Every configuration uses the
same system optimizations and BF16 FFNs. Quantization is applied to the
history written at scale 27; OSR sparsifies scales 27 and 39--41.
RIQ uses $\lambda=1$. For the System + RIQ control only, we retain
OSR + RIQ's read schedule despite using dense attention: interaction-fitted
K scales at 39--41 and reconstruction scales elsewhere. This controlled
exception keeps the reconstructed history representation unchanged when
isolating the effect of sparse attention.
All fidelity metrics retain the original Dense videos as their common
reference, so System with dense attention need not have zero error.

With BF16 history, OSR reduces latency from 68.78 to 49.08 seconds in T2V
and from 69.45 to 49.59 seconds in I2V. At fixed attention mode, RIQ
retains higher PSNR and lower LPIPS than KIVI and QVG while compressing
history by $5.74\times$. This advantage holds under both dense and
corrected sparse attention. These controls establish compatibility;
they do not by themselves demonstrate a synergistic interaction.
Timings include cache encoding and decoding and come from independent
end-to-end runs, rather than isolated codec-overhead measurements.

\begin{table}[!htb]
\centering\small
\caption{\textbf{Attention--quantization configurations at 480p/10s.} All rows use the same system optimizations and BF16 FFNs; System denotes dense attention with these optimizations, distinct from Native Dense in the main table. PSNR and LPIPS use the original unquantized Dense videos as their common reference. KV compression uses the common BF16-history reference including shared statistics (Section~\ref{sec:protocol}); compressed storage includes codec metadata and BF16 tails. Existing rows are repeated for complete comparison; RIQ uses $\lambda=1$ throughout. QVG here denotes the original S1/C256/K64/V64 configuration; Appendix~\ref{sec:storage-matched-qvg} additionally compares the storage-matched S2 configuration.}
\label{tab:attention-quant-config}
\setlength{\tabcolsep}{4pt}
\begin{tabular*}{\textwidth}{@{\extracolsep{\fill}}llccccc@{}}
\toprule
\multicolumn{7}{l}{\textit{T2V}} \\
Configuration & History KV & Time (s)$\downarrow$ & \shortstack{KV compression\\ratio}$\uparrow$ & PSNR$\uparrow$ & LPIPS$\downarrow$ & VBench$\uparrow$ \\
\midrule
System & BF16 & 68.78 & $1.00\times$ & 38.10 & 0.0131 & 81.89 \\
OSR & BF16 & 49.08 & $1.00\times$ & 27.58 & 0.0999 & 82.30 \\
System & KIVI INT2 & 74.43 & $4.86\times$ & 26.99 & 0.2022 & 80.84 \\
OSR & KIVI INT2 & 56.50 & $4.86\times$ & 25.08 & 0.2096 & 80.97 \\
System & QVG INT2 & 67.96 & $6.14\times$ & 26.73 & 0.2245 & 79.25 \\
OSR & QVG INT2 & 52.26 & $6.14\times$ & 24.79 & 0.2291 & 80.30 \\
System & RIQ INT2 & 66.24 & $5.74\times$ & 29.41 & 0.0979 & 82.38 \\
OSR & RIQ INT2 & 46.57 & $5.74\times$ & 27.25 & 0.1105 & 81.68 \\
\midrule
\multicolumn{7}{l}{\textit{I2V}} \\
Configuration & History KV & Time (s)$\downarrow$ & \shortstack{KV compression\\ratio}$\uparrow$ & PSNR$\uparrow$ & LPIPS$\downarrow$ & VBench-I2V$\uparrow$ \\
\midrule
System & BF16 & 69.45 & $1.00\times$ & 39.02 & 0.0131 & 87.28 \\
OSR & BF16 & 49.59 & $1.00\times$ & 28.31 & 0.0980 & 87.46 \\
System & KIVI INT2 & 75.10 & $4.86\times$ & 27.00 & 0.2291 & 81.90 \\
OSR & KIVI INT2 & 56.32 & $4.86\times$ & 25.25 & 0.2286 & 82.74 \\
System & QVG INT2 & 69.25 & $6.14\times$ & 26.99 & 0.2356 & 79.87 \\
OSR & QVG INT2 & 50.75 & $6.14\times$ & 24.93 & 0.2473 & 80.09 \\
System & RIQ INT2 & 67.72 & $5.74\times$ & 30.31 & 0.0926 & 87.21 \\
OSR & RIQ INT2 & 47.93 & $5.74\times$ & 28.13 & 0.1056 & 87.11 \\
\bottomrule
\end{tabular*}
\end{table}

\begingroup

\subsection{Storage-Matched QVG Comparison}
\label{sec:storage-matched-qvg}
QVG-S1 denotes the original S1/C256/K64/V64 configuration; QVG-S2 uses
S2/C128/K32/V32. Here S is the number of progressive residual stages,
C the codebook size, and K/V the key/value group sizes.
Both use INT2 settings, two fitting iterations, FP8 scale storage, and
the same cache scope and OSR configuration. The second configuration
uses approximately the same retained-history storage as RIQ:
5.738$\times$ versus 5.74$\times$ compression under the shared accounting
in Table~\ref{tab:qvg-configurations}. It is a parameter configuration of QVG,
not a separate method. Table~\ref{tab:qvg-configurations}
compares both configurations and repeats RIQ as the storage-matched
reference; the main table retains the original QVG-S1 configuration.

\begin{table}[!htbp]
\centering\small
\caption{\textbf{QVG configurations at 480p/10s.}
S1: S1/C256/K64/V64; S2: S2/C128/K32/V32, approximately matched to RIQ's
retained-history storage. All methods use OSR and the common System
optimizations. QVG-S1 and RIQ are repeated from the main table for complete
comparison}
\label{tab:qvg-configurations}
\setlength{\tabcolsep}{2pt}
\begin{tabularx}{\textwidth}{@{}lC{.8}C{.9}C{1.1}C{1.6}C{.8}C{1}C{1}C{.8}@{}}
\toprule
Method & \shortstack{Time\\(s)$\downarrow$} & Speedup & \shortstack{Global\\density (\%)} & \shortstack{KV compression\\ratio$\uparrow$} & \shortstack{PSNR\\(dB)$\uparrow$} & SSIM$\uparrow$ & LPIPS$\downarrow$ & VB$\uparrow$ \\
\midrule
\multicolumn{9}{l}{\textit{T2V}} \\
OSR + QVG-S1 & 52.26 & $1.34\times$ & 40.38 & $6.14\times$ & 24.79 & 0.6987 & 0.2291 & 80.30 \\
OSR + QVG-S2 & 52.38 & $1.33\times$ & 39.82 & $5.74\times$ & 25.83 & 0.7423 & 0.1588 & 81.05 \\
OSR + RIQ & 46.57 & $1.50\times$ & 39.10 & $5.74\times$ & 27.25 & 0.7895 & 0.1105 & 81.68 \\
\midrule
\multicolumn{9}{l}{\textit{I2V}} \\
OSR + QVG-S1 & 50.75 & $1.38\times$ & 42.83 & $6.14\times$ & 24.93 & 0.7086 & 0.2473 & 80.09 \\
OSR + QVG-S2 & 50.86 & $1.38\times$ & 42.99 & $5.74\times$ & 26.28 & 0.7667 & 0.1595 & 84.07 \\
OSR + RIQ & 47.93 & $1.47\times$ & 42.66 & $5.74\times$ & 28.13 & 0.8150 & 0.1056 & 87.11 \\
\bottomrule
\end{tabularx}
\end{table}

\par\endgroup

\subsection{System-Level Speed--Quality Trade-off}
\label{sec:speed-quality-tradeoff}

\paragraph{End-to-end deployment comparison.}
We compare two complete inference configurations on 720p/5s T2V:
our FastSTAR reimplementation, and our OSR-based system
with FFN FP8. Both use the common System optimizations in
Appendix~\ref{sec:system-support}, the same inputs and generation settings,
and the same dense timing reference. The comparison characterizes the
end-to-end trade-offs of these configurations.

\begin{figure}[!tbp]
 \centering
 \includegraphics[width=\textwidth]{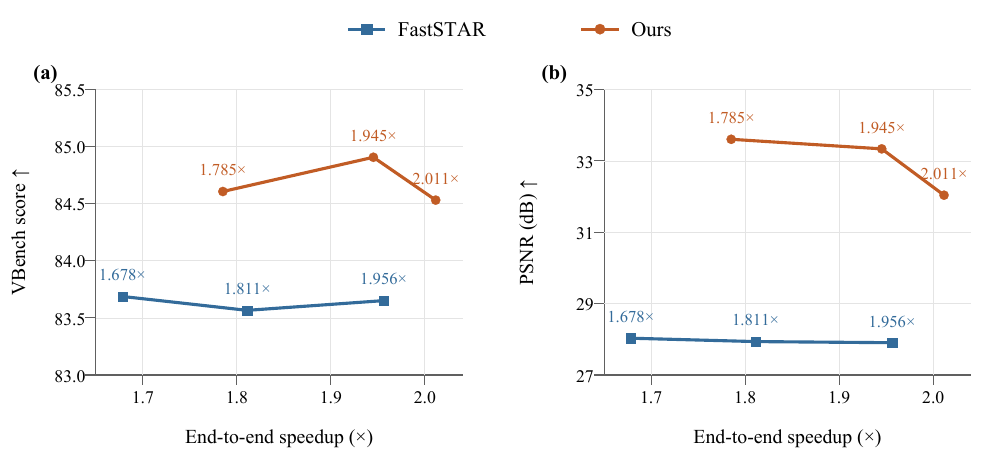}
 \caption{\textbf{Speed--quality trade-off on 720p/5s T2V.} The same three selected operating points per method are evaluated by (a) VBench total and (b) frame-averaged PSNR relative to Dense. Lines connect measurements; all points use the same inputs and dense reference.}
 \label{fig:speed-quality}
\end{figure}

Figure~\ref{fig:speed-quality} shows three evaluated operating points per
configuration, spanning measured speedups of $1.68\times$--$2.01\times$.
FastSTAR varies its final pruning ratio while keeping the preceding three
ratios at $(0.2,0.3,0.4)$. OSR varies $\tau$, retaining $\gamma=0.3$,
64-token blocks, historical and current sparsification. 
Both panels use measured end-to-end speedup on the horizontal axis;
the vertical axes report VBench total and frame-averaged PSNR relative
to Dense. Under the evaluated deployment configurations, our OSR-based system achieves 
slightly higher end-to-end speedup than our FastSTAR reimplementation, while maintaining higher VBench scores
and better fidelity to dense outputs.

\begingroup

\subsection{Controlled Decoding and Execution Comparison}
\label{sec:matched-execution}

\paragraph{Comparison setup.}
We compare OSR with BF16 history, unfused KIVI, unfused QVG, unfused RIQ,
and fused RIQ on H200 at 480p/10s. QVG includes both configurations in
Appendix~\ref{sec:storage-matched-qvg}. All methods share the same model,
System optimizations, BF16 FFN, and OSR policy.
Unfused decoders first reconstruct contiguous BF16 KV tensors in
batch--head--token--channel order, including unquantized tails, then use
the same layout preparation and OSR executor. Fused RIQ combines
decoding/restoration with layout preparation. This comparison therefore
holds downstream execution fixed while retaining each codec's decoder.

\paragraph{Kernel timing.}
We reuse captured queries and source KV with a fixed BF16 routing mask
at layer 18 on the first visit to scales 40 and 41.
Timing includes decoding, layout preparation, attention, and merging,
but excludes cache encoding and routing. We report median CUDA-event
latency after ten warm-ups and 15 rounds of five repeats
(Table~\ref{tab:matched-kernel}).

\begin{table}[!htbp]
\centering\small
\caption{\textbf{Controlled decode and attention execution on H200.}
Latency in ms at 480p/10s with fixed BF16 routes and a common decoded
layout and OSR executor. Timing includes decoding, layout preparation,
attention, and merging, excluding the selector and cache writes.
QVG uses the storage-matched S2/C128/K32/V32 configuration.}
\label{tab:matched-kernel}
\setlength{\tabcolsep}{5pt}
\begin{tabularx}{\textwidth}{@{}lC{1}C{1}C{1}C{1}C{1}@{}}
\toprule
Scale & \shortstack{OSR\\BF16} & + KIVI & \shortstack{+ QVG\\matched} & \shortstack{+ RIQ\\unfused} & \shortstack{+ RIQ\\fused} \\
\midrule
40 & 15.430 & 20.443 & 16.592 & 16.349 & \textbf{13.460} \\
41 & 22.340 & 27.523 & 23.817 & 23.233 & \textbf{19.207} \\
\bottomrule
\end{tabularx}
\end{table}

Unfused RIQ has latency close to storage-matched QVG; fusion saves an
additional 2.89/4.03\,ms per call at scales 40/41.

\paragraph{End-to-end timing.}
We use the first ten inputs from T2V evaluation manifest with
seed 42. Each method receives one full-generation warm-up,
followed by one timed generation per input. We reuse the loaded model,
rotate method order across inputs, and synchronize the GPU before and
after generation. Table~\ref{tab:matched-e2e} reports mean latency,
including routing and KV encoding/decoding.

\begin{table}[!htbp]
\centering\small
\caption{\textbf{End-to-end latency with controlled decode/layout execution.}
Seconds, averaged over ten paired 480p/10s T2V inputs per task after warm-up.
All arms share System optimizations and the OSR policy; unfused codecs
materialize a common BF16 layout. QVG-S2 approximately matches RIQ's
storage. These subset timings are separate from the main-table means.}
\label{tab:matched-e2e}
\setlength{\tabcolsep}{6pt}
\begin{tabular*}{0.92\textwidth}{@{\extracolsep{\fill}}lc@{}}
\toprule
Configuration & T2V (s)$\downarrow$  \\
\midrule
OSR + BF16 history & 49.882  \\
OSR + KIVI & 56.895  \\
OSR + QVG-S1 & 52.548  \\
OSR + QVG-S2 (matched storage) & 52.662  \\
OSR + RIQ, unfused & 49.737 \\
OSR + RIQ, fused & \textbf{47.367} \\
\bottomrule
\end{tabular*}
\end{table}

On T2V, unfused RIQ reduces end-to-end latency by 5.6\% relative to storage-matched QVG. Fusing RIQ decoding with layout preparation further reduces latency by 2.37 s, corresponding to 4.8\% of unfused RIQ latency..

\par\endgroup

\begingroup

\subsection{Longer Autoregressive Continuation}
\label{sec:interact-rollout}

\paragraph{Setup and adaptation.}
InfinityStar-Interact generates successive clips from the preceding
latent video and a fixed first-frame anchor, rebuilding a bounded
semantic/detail KV context each round. We evaluate at 480p on ten inputs: For each input, all four methods use the same reference and fixed continuation prompt, generating five five-second continuations with their own latent feedback: 25 new seconds, or 400 frames at 16 fps.

Our system adaptation avoids retaining current-scale KV that has no
later consumer and reuses the OSR/RIQ execution kernels. History prefill
remains dense. OSR uses local scales 11--13 with
$(\tau,\gamma,\kappa)=(1.6,0.3,0.5)$.
RIQ compresses complete 64-token semantic/detail history blocks.
Text and incomplete tails remain BF16, and FFN FP8 is disabled.

\paragraph{Evaluation.}
We compare native Dense, OSR, Dense + RIQ, and OSR + RIQ on H200.
Each method/input receives a five-second warm-up followed by three
synchronized 25-second runs, with method order rotated across repeats.

\begin{table}[!htb]

\centering\small
\caption{\textbf{Efficiency and history compression for 25-second continuation.}}
\label{tab:interact-25s-efficiency}
\setlength{\tabcolsep}{4pt}
\begin{tabular*}{\textwidth}{@{\extracolsep{\fill}}lccc@{}}
\toprule
Method & Time (s)$\downarrow$ & Speedup$\uparrow$ & KV compression$\uparrow$ \\
\midrule
Dense & 141.92 & $1.00\times$ & -- \\
OSR & 97.90 & $1.45\times$ & -- \\
Dense + RIQ & 143.63 & $0.99\times$ & $5.37\times$ \\
OSR + RIQ & 99.49 & $1.43\times$ & $5.37\times$ \\
\bottomrule
\end{tabular*}
\end{table}

\begin{table}[!htb]

\centering\small
\caption{\textbf{ VBench dimensions for complete 25-second continuations.}}
\label{tab:interact-25s-vbench}
\setlength{\tabcolsep}{4pt}
\begin{tabular*}{\textwidth}{@{\extracolsep{\fill}}lcccc@{}}
\toprule
Dimension & Dense & OSR & Dense + RIQ & OSR + RIQ \\
\midrule
Subject consistency & 93.227 & 92.793 & 94.422 & 93.770 \\
Background consistency & 96.460 & 96.542 & 97.308 & 97.043 \\
Motion smoothness & 99.196 & 99.196 & 99.157 & 99.194 \\
Aesthetic quality & 67.181 & 67.353 & 69.463 & 70.069 \\
Imaging quality & 71.210 & 70.012 & 71.580 & 69.484 \\
Text consistency & 27.838 & 27.224 & 28.171 & 27.737 \\
\bottomrule
\end{tabular*}
\end{table}

\par\endgroup

\subsection{Benchmark Decomposition and Uncertainty}
\label{sec:benchmark-uncertainty}

\paragraph{Score decomposition.}
Tables~\ref{tab:vbench-ci-720} and~\ref{tab:vbench-ci-480} decompose the
main-table results, the System controls, and the additional dense-attention
quantization configurations using official normalization
and weights. On the 0--100 scale, T2V uses
$\mathrm{Total}=(4\,\mathrm{Quality}+\mathrm{Semantic})/5$,
whereas I2V uses
$\mathrm{Total}=(\mathrm{Quality}+\mathrm{Alignment})/2$.
T2V aggregates seven quality and nine semantic dimensions; I2V aggregates
six quality dimensions and three alignment dimensions (image--subject,
image--background, and camera motion), with camera-motion weight 0.1.

\paragraph{Paired bootstrap.}
We compute pointwise 95\% percentile intervals~\citep{efron1979bootstrap}
from 10,000 bootstrap replicates of the evaluated inputs for each workload.
The sampling unit is a prompt for T2V and an image--prompt pair for I2V.
Inputs are stratified by their evaluated
dimension membership, preserving each dimension's sample count.
Within a replicate, all methods share the sampled input multiplicities,
and an input shared by several dimensions receives the same multiplicity
in each. We recompute the official dimension normalization, group scores,
and total for every replicate; $\Delta$Total is paired against Dense.
The intervals quantify variability across the evaluated inputs.

\paragraph{Interpretation.}
At 720p/5s, OSR differs from Dense by $+0.056$/$-0.035$ total-score
points for T2V/I2V; with FFN FP8, the differences are $-0.230$/$-0.271$.
At 480p/10s, OSR with RIQ differs by $-0.216$/$-0.191$ points.
The intervals for I2V OSR with FP8 and T2V OSR with RIQ are below zero,
indicating small measured score reductions.
An interval containing zero does not establish equivalence; the
decompositions and paired differences contextualize the aggregate scores
alongside the fidelity metrics in the main tables.

\providecommand{\VBinterval}[3]{#1\,{\footnotesize[#2,\,#3]}}

\begin{table}[!htb]
 \setlength{\abovecaptionskip}{4pt}
 \setlength{\belowcaptionskip}{4pt}
 \caption{\textbf{720p/5s benchmark decomposition.} Entries show scores and pointwise 95\% bootstrap intervals. All scores use the 0--100 scale; $\Delta$Total is the paired difference from Dense in score points. System retains dense attention and BF16 KV/FFNs.
}
 \label{tab:vbench-ci-720}
 \centering\small
 \setlength{\tabcolsep}{2pt}
 \renewcommand{\arraystretch}{1.0}
 \begin{tabular*}{\textwidth}{@{\extracolsep{\fill}}lcccc@{}}
 \toprule
 \multicolumn{5}{l}{\textit{T2V}} \\
 Method & Quality$\uparrow$ & Semantic$\uparrow$ & Total$\uparrow$ & $\Delta$Total \\
 \midrule
 Dense & \VBinterval{83.96}{81.51}{86.37} & \VBinterval{87.96}{83.97}{91.35} & \VBinterval{84.76}{82.59}{86.91} & -- \\
 System & \VBinterval{83.99}{81.55}{86.40} & \VBinterval{88.15}{84.12}{91.66} & \VBinterval{84.82}{82.65}{86.95} & \VBinterval{+0.059}{-0.128}{+0.316} \\
 PISA & \VBinterval{83.13}{80.61}{85.64} & \VBinterval{87.91}{83.91}{91.29} & \VBinterval{84.09}{81.87}{86.30} & \VBinterval{-0.675}{-1.983}{+0.091} \\
 Sol-Attn & \VBinterval{83.13}{80.62}{85.60} & \VBinterval{87.43}{82.73}{91.59} & \VBinterval{83.99}{81.72}{86.25} & \VBinterval{-0.775}{-2.197}{+0.149} \\
 SVG2 & \VBinterval{83.05}{80.52}{85.56} & \VBinterval{87.94}{83.81}{91.39} & \VBinterval{84.03}{81.83}{86.23} & \VBinterval{-0.732}{-2.056}{+0.043} \\
 SVG-EAR & \VBinterval{83.76}{81.28}{86.18} & \VBinterval{88.10}{84.05}{91.54} & \VBinterval{84.63}{82.46}{86.75} & \VBinterval{-0.134}{-0.308}{+0.042} \\
 SparSTAR & \VBinterval{83.11}{80.59}{85.61} & \VBinterval{87.39}{83.15}{91.06} & \VBinterval{83.96}{81.71}{86.22} & \VBinterval{-0.797}{-2.132}{-0.019} \\
 FastSTAR & \VBinterval{82.72}{80.29}{85.15} & \VBinterval{87.58}{83.23}{91.22} & \VBinterval{83.69}{81.50}{85.85} & \VBinterval{-1.074}{-2.498}{-0.132} \\
 OSR & \VBinterval{83.82}{81.35}{86.24} & \VBinterval{88.82}{84.78}{92.22} & \VBinterval{84.82}{82.67}{86.96} & \VBinterval{+0.056}{-0.206}{+0.377} \\
 OSR + FP8 & \VBinterval{83.83}{81.35}{86.27} & \VBinterval{87.33}{83.04}{91.16} & \VBinterval{84.53}{82.32}{86.71} & \VBinterval{-0.230}{-0.567}{+0.133} \\
 \midrule
 \multicolumn{5}{l}{\textit{I2V}} \\
 Method & Quality$\uparrow$ & Alignment$\uparrow$ & Total$\uparrow$ & $\Delta$Total \\
 \midrule
 Dense & \VBinterval{80.89}{79.75}{81.98} & \VBinterval{96.01}{94.74}{97.26} & \VBinterval{88.45}{87.60}{89.31} & -- \\
 System & \VBinterval{80.85}{79.71}{81.93} & \VBinterval{96.00}{94.73}{97.25} & \VBinterval{88.42}{87.57}{89.28} & \VBinterval{-0.025}{-0.055}{+0.004} \\
 PISA & \VBinterval{79.11}{77.87}{80.33} & \VBinterval{95.07}{93.77}{96.38} & \VBinterval{87.09}{86.18}{88.01} & \VBinterval{-1.355}{-1.877}{-0.929} \\
 Sol-Attn & \VBinterval{80.58}{79.44}{81.69} & \VBinterval{95.53}{94.24}{96.80} & \VBinterval{88.05}{87.19}{88.93} & \VBinterval{-0.394}{-0.811}{-0.126} \\
 SVG2 & \VBinterval{80.56}{79.42}{81.67} & \VBinterval{95.51}{94.23}{96.80} & \VBinterval{88.04}{87.17}{88.91} & \VBinterval{-0.412}{-0.824}{-0.138} \\
 SVG-EAR & \VBinterval{80.58}{79.44}{81.69} & \VBinterval{95.59}{94.30}{96.86} & \VBinterval{88.08}{87.23}{88.95} & \VBinterval{-0.365}{-0.782}{-0.091} \\
 SparSTAR & \VBinterval{80.70}{79.56}{81.80} & \VBinterval{95.60}{94.32}{96.87} & \VBinterval{88.15}{87.29}{89.02} & \VBinterval{-0.297}{-0.714}{-0.029} \\
 FastSTAR & \VBinterval{79.72}{78.54}{80.88} & \VBinterval{95.25}{93.95}{96.54} & \VBinterval{87.48}{86.60}{88.36} & \VBinterval{-0.965}{-1.421}{-0.602} \\
 OSR & \VBinterval{80.85}{79.70}{81.95} & \VBinterval{95.98}{94.71}{97.23} & \VBinterval{88.41}{87.56}{89.27} & \VBinterval{-0.035}{-0.073}{+0.004} \\
 OSR + FP8 & \VBinterval{80.71}{79.57}{81.82} & \VBinterval{95.64}{94.36}{96.92} & \VBinterval{88.18}{87.32}{89.05} & \VBinterval{-0.271}{-0.687}{-0.009} \\
 \bottomrule
 \end{tabular*}
\end{table}

\begin{table}[!htb]
\setlength{\abovecaptionskip}{4pt}
\setlength{\belowcaptionskip}{4pt}

 \caption{\textbf{480p/10s benchmark decomposition.} Notation and bootstrap protocol follow Table~\ref{tab:vbench-ci-720}. System + codec rows retain dense attention with System optimizations. RIQ uses $\lambda=1$, consistently with the main table and Table~\ref{tab:attention-quant-config}.}
 \label{tab:vbench-ci-480}
 \centering\small
 \setlength{\tabcolsep}{2pt}
 \renewcommand{\arraystretch}{1.0}
 \begin{tabular*}{\textwidth}{@{\extracolsep{\fill}}lcccc@{}}
 \toprule
 \multicolumn{5}{l}{\textit{T2V}} \\
 Method & Quality$\uparrow$ & Semantic$\uparrow$ & Total$\uparrow$ & $\Delta$Total \\
 \midrule
 Dense & \VBinterval{81.24}{78.49}{83.84} & \VBinterval{84.51}{79.08}{89.65} & \VBinterval{81.89}{79.42}{84.27} & -- \\
 System & \VBinterval{81.29}{78.54}{83.88} & \VBinterval{84.32}{78.69}{89.51} & \VBinterval{81.89}{79.42}{84.28} & \VBinterval{+0.002}{-0.137}{+0.132} \\
 OSR & \VBinterval{81.94}{79.19}{84.44} & \VBinterval{83.71}{78.16}{88.96} & \VBinterval{82.30}{79.73}{84.68} & \VBinterval{+0.406}{-0.358}{+1.723} \\
 OSR + KIVI & \VBinterval{80.65}{77.78}{83.19} & \VBinterval{82.24}{76.72}{87.58} & \VBinterval{80.97}{78.32}{83.33} & \VBinterval{-0.925}{-2.368}{+0.858} \\
 OSR + QVG & \VBinterval{79.73}{76.99}{82.35} & \VBinterval{82.60}{76.98}{87.83} & \VBinterval{80.30}{77.76}{82.70} & \VBinterval{-1.591}{-2.607}{-0.102} \\
 System + KIVI & \VBinterval{80.51}{77.66}{83.02} & \VBinterval{82.14}{76.57}{87.37} & \VBinterval{80.84}{78.22}{83.19} & \VBinterval{-1.054}{-2.480}{+0.707} \\
System + QVG & \VBinterval{78.54}{75.90}{81.16} & \VBinterval{82.07}{76.63}{87.34} & \VBinterval{79.25}{76.81}{81.64} & \VBinterval{-2.646}{-3.262}{-2.050} \\
System + RIQ & \VBinterval{81.93}{79.13}{84.53} & \VBinterval{84.20}{78.65}{89.35} & \VBinterval{82.38}{79.80}{84.80} & \VBinterval{+0.487}{-0.237}{+1.760} \\
OSR + RIQ & \VBinterval{81.21}{78.48}{83.82} & \VBinterval{83.53}{78.05}{88.74} & \VBinterval{81.68}{79.23}{84.06} & \VBinterval{-0.216}{-0.405}{-0.043} \\
 \midrule
 \multicolumn{5}{l}{\textit{I2V}} \\
 Method & Quality$\uparrow$ & Alignment$\uparrow$ & Total$\uparrow$ & $\Delta$Total \\
 \midrule
 Dense & \VBinterval{78.24}{77.21}{79.32} & \VBinterval{96.35}{95.13}{97.47} & \VBinterval{87.30}{86.48}{88.06} & -- \\
 System & \VBinterval{78.22}{77.18}{79.29} & \VBinterval{96.34}{95.11}{97.46} & \VBinterval{87.28}{86.47}{88.04} & \VBinterval{-0.018}{-0.042}{+0.006} \\
 OSR & \VBinterval{78.52}{77.45}{79.64} & \VBinterval{96.40}{95.17}{97.51} & \VBinterval{87.46}{86.65}{88.24} & \VBinterval{+0.162}{-0.124}{+0.493} \\
 OSR + KIVI & \VBinterval{73.93}{72.85}{75.04} & \VBinterval{91.54}{89.95}{93.01} & \VBinterval{82.74}{81.69}{83.72} & \VBinterval{-4.562}{-5.419}{-3.788} \\
 OSR + QVG & \VBinterval{73.76}{72.65}{74.87} & \VBinterval{86.43}{84.55}{88.23} & \VBinterval{80.09}{78.94}{81.23} & \VBinterval{-7.206}{-8.263}{-6.237} \\
 System + KIVI & \VBinterval{73.56}{72.41}{74.70} & \VBinterval{90.24}{88.65}{91.77} & \VBinterval{81.90}{80.84}{82.90} & \VBinterval{-5.398}{-6.296}{-4.582} \\
System + QVG & \VBinterval{73.29}{72.22}{74.36} & \VBinterval{86.44}{84.56}{88.21} & \VBinterval{79.87}{78.69}{80.98} & \VBinterval{-7.433}{-8.454}{-6.497} \\
System + RIQ & \VBinterval{78.13}{77.11}{79.17} & \VBinterval{96.29}{95.06}{97.38} & \VBinterval{87.21}{86.42}{87.96} & \VBinterval{-0.091}{-0.391}{+0.209} \\
OSR + RIQ & \VBinterval{77.82}{76.79}{78.86} & \VBinterval{96.40}{95.17}{97.49} & \VBinterval{87.11}{86.33}{87.86} & \VBinterval{-0.191}{-0.542}{+0.146} \\
 \bottomrule
 \end{tabular*}
\end{table}

\clearpage
\section{Qualitative Examples}
\label{sec:qualitative-appendix}

\begin{figure}[!htbp]
 \centering
 \makebox[\textwidth][c]{%
  \includegraphics[width=\textwidth,height=0.80\textheight,keepaspectratio]{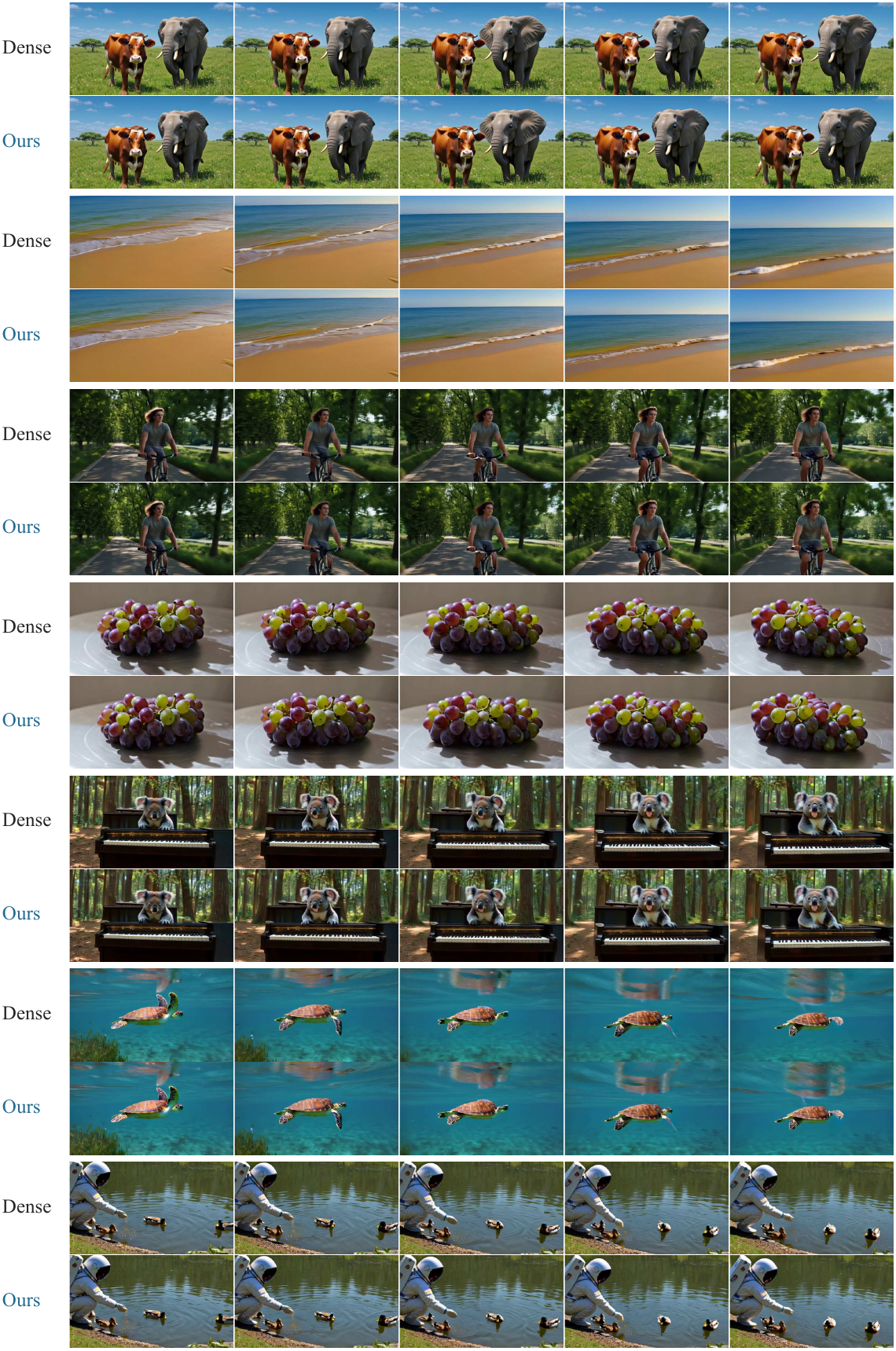}}
 \caption{\textbf{720p/5s T2V.} Seven selected examples comparing Dense and OSR with FFN FP8 (Ours). Each pair contains five aligned keyframes.}
 \label{fig:examples-t2v720}
\end{figure}

\begin{figure}[!htbp]
 \centering
 \makebox[\textwidth][c]{%
  \includegraphics[width=\textwidth,height=0.80\textheight,keepaspectratio]{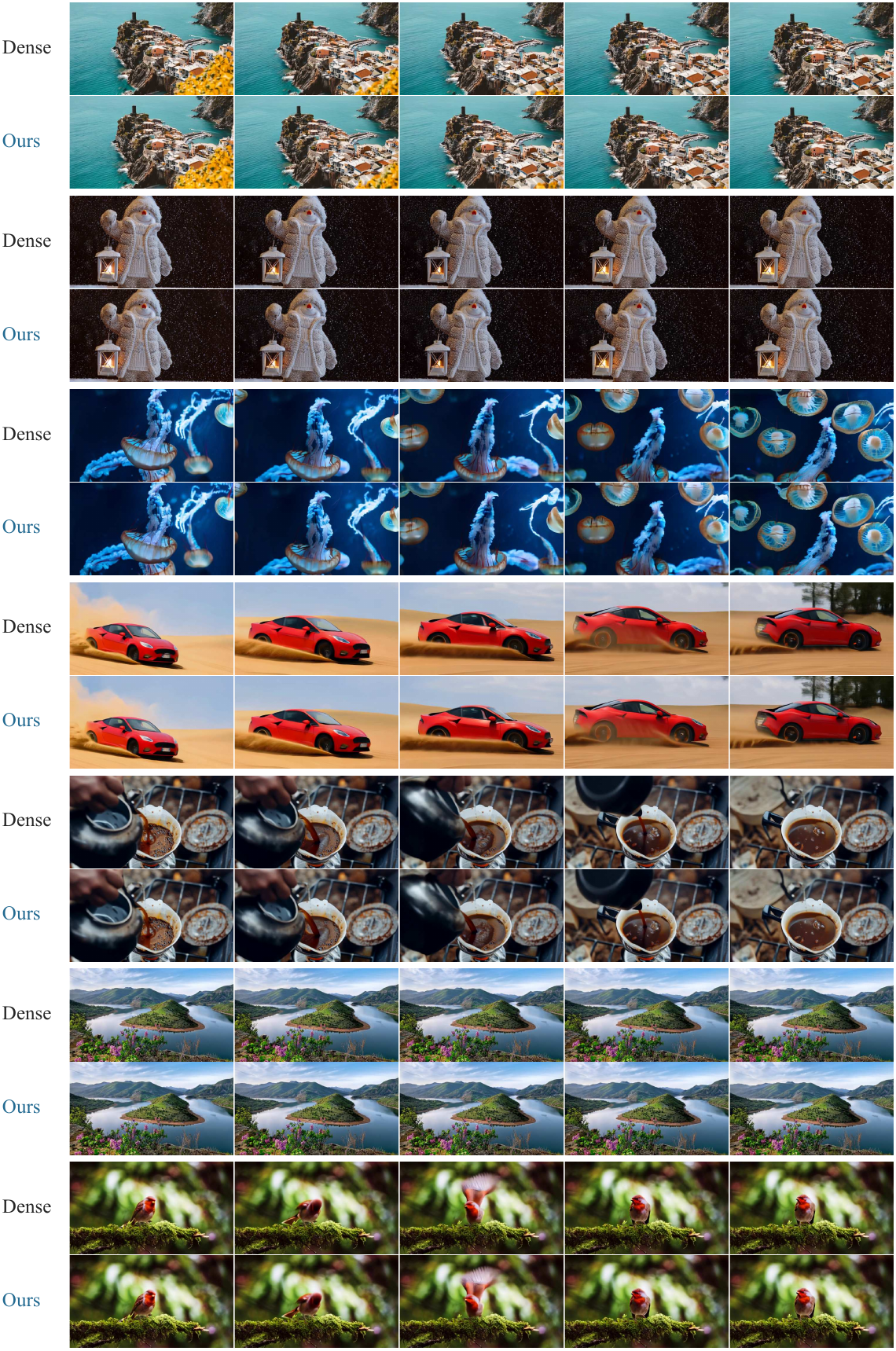}}
 \caption{\textbf{720p/5s I2V.} Seven selected examples comparing Dense and OSR with FFN FP8 (Ours). Each pair contains five aligned keyframes.}
 \label{fig:examples-i2v720}
\end{figure}

\begin{figure}[!htbp]
 \centering
 \makebox[\textwidth][c]{%
  \includegraphics[width=\textwidth,height=0.80\textheight,keepaspectratio]{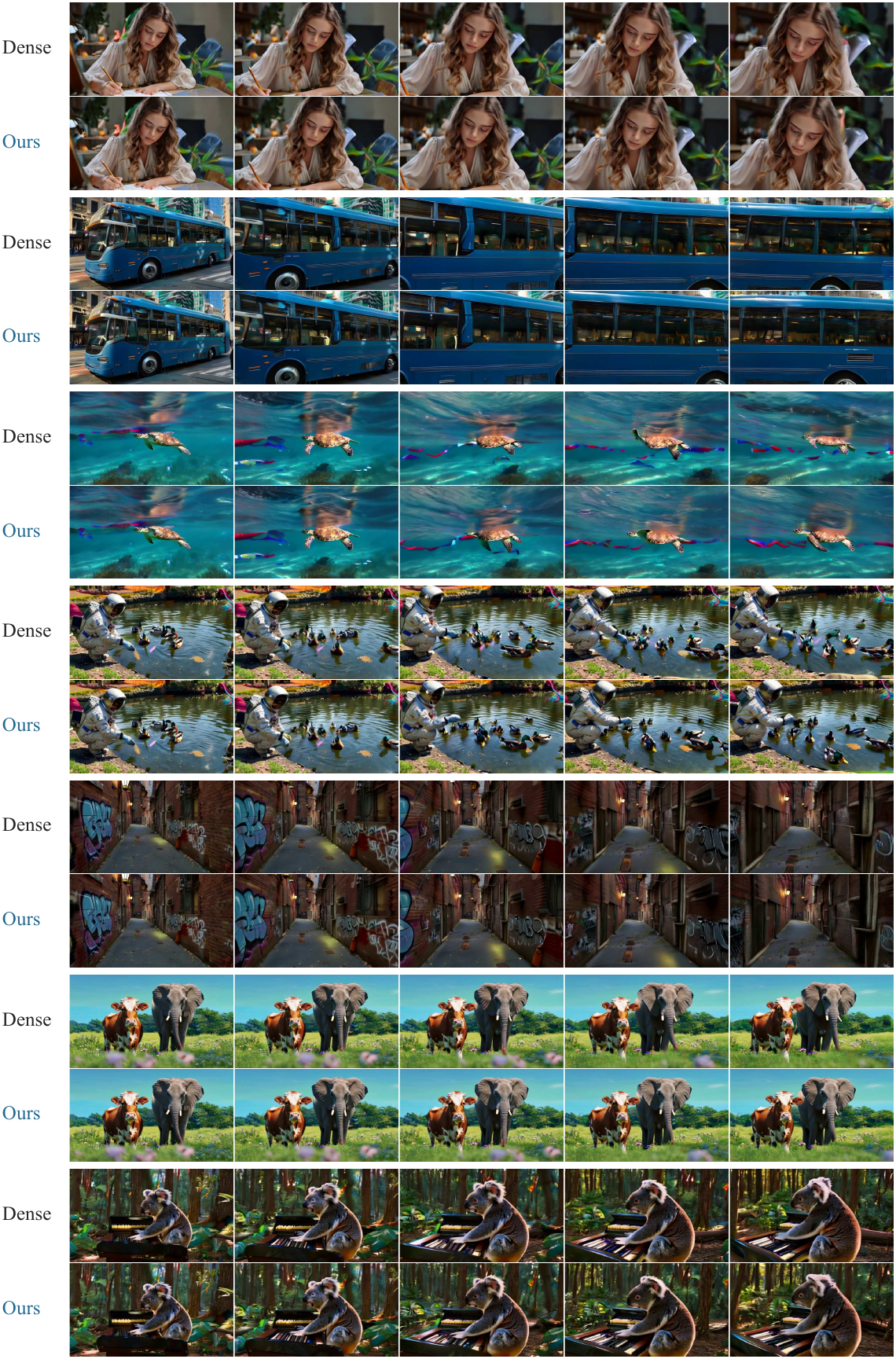}}
 \caption{\textbf{480p/10s T2V.} Seven selected examples comparing Dense and OSR with RIQ (Ours). Each pair contains five aligned keyframes.}
 \label{fig:examples-t2v480}
\end{figure}

\begin{figure}[!htbp]
 \centering
 \makebox[\textwidth][c]{%
  \includegraphics[width=\textwidth,height=0.80\textheight,keepaspectratio]{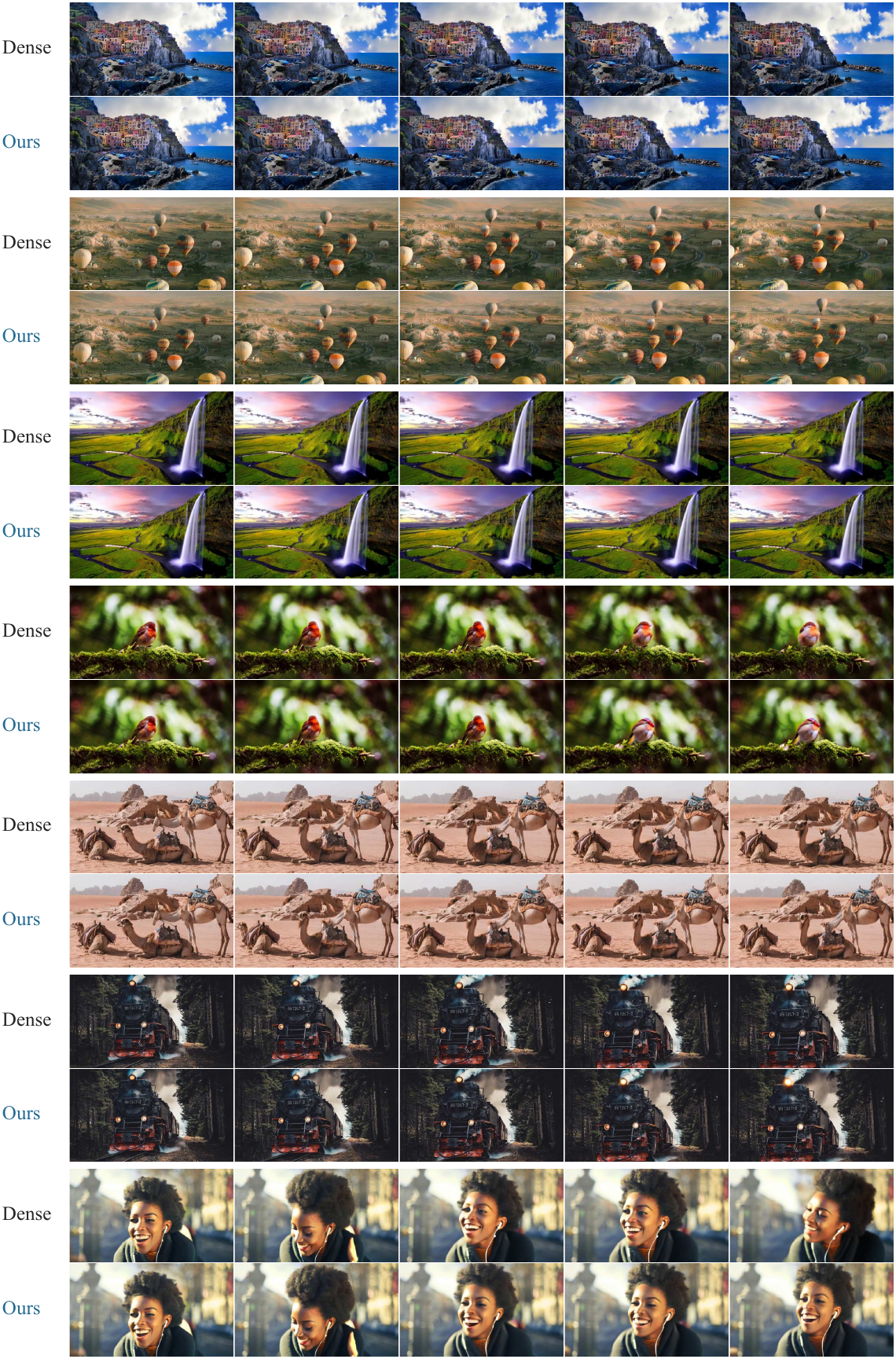}}
 \caption{\textbf{480p/10s I2V.} Seven selected examples comparing Dense and OSR with RIQ (Ours). Each pair contains five aligned keyframes.}
 \label{fig:examples-i2v480}
\end{figure}

Figures~\ref{fig:examples-t2v720}--\ref{fig:examples-i2v480} provide
selected qualitative comparisons for each workload and task. Every pair
uses the same input and five uniformly spaced, temporally aligned
keyframes; identifiers are retained in the artifact.

\end{document}